%% file: main.tex
\documentclass[sigconf,9pt]{acmart}

\input{preamble/0_packages}
\input{preamble/0_config}
\input{preamble/0_macros}

\setcopyright{none}
\renewcommand\footnotetextcopyrightpermission[1]{}

\begin{document}

\title[\Sysname]{\Sysname: Infrastructure-less Cooperative SLAM with Feed-forward 3D Reconstruction Priors}
\author{Justin Yue$^{1}$, Anatulya Nandi$^{2}$, Neda Farahmandi$^{1}$, Stanley Lew$^{1}$, Xiang Chen$^{3}$,\\ Jiasi Chen$^{3}$, Srikanth V. Krishnamurthy$^{1}$, Hang Qiu$^{1}$}
\affiliation{%
  \institution{$^{1}$University of California, Riverside \quad $^{2}$University of Illinois Urbana-Champaign \quad $^{3}$University of Michigan}
  \country{}
}
\email{{jyue009, nfara011, slew013, krish, hangq}@ucr.edu, nandi6@illinois.edu, {xiangch, jiasi}@umich.edu}
\renewcommand{\shortauthors}{Yue et al.}


\input{sections/0_abstract}
    \maketitle

\input{sections/1_intro}

\input{sections/2_background}
\input{sections/3_design}
\input{sections/4_eval}

\input{sections/5_discussion}

\input{sections/6_related_works}
\input{sections/7_conclusion}

\newpage
\balance
\bibliographystyle{abbrvnat}
\bibliography{references.bib}
\newpage
\appendix
\input{sections/z_appendix}
\end{document}

%% file: preamble/0_packages.tex
\usepackage{amsmath,amsfonts}
\usepackage[T1]{fontenc}
\usepackage[utf8]{inputenc}
\usepackage{upquote}
\usepackage{graphicx,grffile}
\usepackage{algorithm, algpseudocode}
\usepackage{multirow}
\usepackage{multicol}
\usepackage{xspace}
\usepackage{tabularx}
\usepackage{ragged2e}
\usepackage{booktabs}
\usepackage{paralist}
\usepackage[american]{babel}
\usepackage[shortlabels]{enumitem}
\usepackage{courier,color,wrapfig}
\usepackage{balance}
\usepackage{enumitem}
\usepackage{epstopdf}
\usepackage{booktabs}
\usepackage{url}
\usepackage{pifont}
\usepackage{subfigure}
\usepackage{tikz}
\usepackage{mathtools}
\usepackage[normalem]{ulem}
\usepackage{etoolbox}
\usepackage{ifthen}
\usepackage[textsize=tiny]{todonotes}
\usepackage{tikz}
\usetikzlibrary[calc,intersections,through,backgrounds,arrows,positioning,decorations.pathmorphing,fit]
\usepackage[compact]{titlesec}
\usepackage{caption}

%% file: preamble/0_config.tex
\makeatletter
\def\maxwidth{\ifdim\Gin@nat@width>\linewidth\linewidth\else\Gin@nat@width\fi}
\def\maxheight{\ifdim\Gin@nat@height>\textheight\textheight\else\Gin@nat@height\fi}
\makeatother
\setkeys{Gin}{width=\maxwidth,height=\maxheight,keepaspectratio}
\makeatletter
\g@addto@macro{\UrlBreaks}{\UrlOrds}
\makeatother

\makeatletter
\let\origsection\section
\let\origsubsection\subsection
\let\origsubsubsection\subsubsection

\renewcommand\section{\@ifstar{\starsection}{\nostarsection}}
\renewcommand\subsection{\@ifstar{\starsubsection}{\nostarsubsection}}
\renewcommand\subsubsection{\@ifstar{\starsubsubsection}{\nostarsubsubsection}}

\newcommand\sectionprelude{\vspace{-0.5ex}}
\newcommand\sectionpostlude{\vspace{-1ex}}

\newcommand\subsectionprelude{\vspace{-0.5ex}}
\newcommand\subsectionpostlude{\vspace{-0.5ex}}

\newcommand\subsubsectionprelude{\vspace{-0ex}}
\newcommand\subsubsectionpostlude{\vspace{-0.5ex}}

\newcommand\nostarsection[1]{\sectionprelude\origsection{#1}\sectionpostlude}
\newcommand\starsection[1]{\sectionprelude\origsection*{#1}\sectionpostlude}

\newcommand\nostarsubsection[1]{\subsectionprelude\origsubsection{#1}\subsectionpostlude}
\newcommand\starsubsection[1]{\subsectionprelude\origsubsection*{#1}\subsectionpostlude}

\newcommand\nostarsubsubsection[1]{\subsubsectionprelude\origsubsubsection{#1}\subsubsectionpostlude}
\newcommand\starsubsubsection[1]{\subsubsectionprelude\origsubsubsection*{#1}\subsubsectionpostlude}

\makeatother

\newcommand\paraspace{\vspace*{0.5ex}}
\providecommand\parab[1]{\paraspace\noindent\textbf{#1}}
\providecommand\parae[1]{\paraspace\noindent\textit{#1}}

\apptocmd\normalsize{%
\abovedisplayskip=5pt
\abovedisplayshortskip=5pt
\belowdisplayskip=5pt
\belowdisplayshortskip=5pt
}{}{}

\algnewcommand\INPUT{\item[\textbf{Input:}]}%
\algnewcommand\OUTPUT{\item[\textbf{Output:}]}%

\savebox\strutbox{$\vphantom{\dfrac10}$}


%% file: preamble/0_macros.tex
\newcommand{\Sysname}{\textsc{Coop3rSLAM}\xspace}
\newcommand{\sysname}{\textsc{Coop3rSLAM}\xspace}

\newcommand{\bestmean}[1]{\textcolor{blue!60!black}{\mathbf{#1}}}
\newcommand{\beststd}[1]{\textcolor{blue!60!black}{\mathbf{\underline{#1}}}}

\DeclareMathDelimiter{(}{\mathopen} {operators}{"28}{largesymbols}{"00}
\DeclareMathDelimiter{)}{\mathclose}{operators}{"29}{largesymbols}{"01}

\newcommand{\ie}{\textit{i.e.,}\xspace}
\newcommand{\eg}{\textit{e.g.,}\xspace}

\newcommand{\secref}[1]{\S\ref{#1}}
\newcommand{\figref}[1]{Figure~\ref{#1}}
\newcommand{\tabref}[1]{Table~\ref{#1}}

\newcommand{\appref}[1]{Appendix~\ref{#1}}

%% file: sections/0_abstract.tex
\begin{abstract}
Cooperative simultaneous localization and mapping (C-SLAM) underpins emerging multi-agent applications such as collaborative AR/VR and multi-agent robotics.
While decentralized C-SLAM removes the reliance on central infrastructure, existing systems typically exchange sparse visual features over peer-to-peer links and rely on coupled joint pose graph optimization (PGO), where noisy inter-agent constraints can compound errors and deform locally consistent maps.
In this paper, we present \Sysname, a decentralized, infrastructure-less monocular cooperative SLAM framework powered by dense 3D reconstruction priors from vision foundation models. 
Rather than coupling peer trajectories all together in a joint PGO, \Sysname decouples local trajectory optimization from inter-agent alignment: first, incoming peer keyframes are relocalized directly into each receiver's local map, turning the subsequent multi-agent merging and alignment step into a lightweight direct correspondence problem.
To remain practical over peer-to-peer links, \Sysname further combines selective sharing with compression to minimize transmitted feature payloads.
Evaluation on a public benchmark demonstrates that \Sysname achieves the lowest overall error (5.80\,cm ATE RMSE), improving global map accuracy by 32.3\%--65.7\% over decentralized baselines while matching or surpassing centralized systems with 2.7$\times$--43.2$\times$ lower data transmission. On real-world benchmarks, \Sysname further reduces error by 85.9\% over a commercial method, while our four-agent prototype incurs minimal overhead of 0.7\,GB more GPU memory at 8.6\,FPS.
\end{abstract} 

%% file: sections/1_intro.tex
\section{Introduction} 
\label{sec:intro}

Cooperative simultaneous localization and mapping (C-SLAM) enables multiple agents to collaboratively construct and localize within a shared map of an environment. Such capabilities help establish the correspondence between individual agents' scene understandings that is critical to a broad range of applications, including multi-robot exploration, infrastructure inspection, and multi-user mixed reality (XR). The precision of the common global frame, and in turn the established correspondences, often determines the quality of these applications (\eg whether the position of a common XR object can be rendered consistently across different user headsets). 

Conventional C-SLAM approaches~\cite{Ben2022,Jingao2022,Fawad2020,Schmuck2019} and commercial solutions~\cite{google_cloud_anchors} rely heavily on a centralized architecture, where an edge or cloud server maintains a global map or global anchors, collects new observations from each agent via stable high-throughput connections, and performs heavy global pose graph optimizations (PGO) to refine all agents' maps. However, pre-existing maps, network connections to a remote server, and compute resources may not always be available, and they limit deployable scenarios. It is desirable to remove these dependencies and establish collaboration in an on-demand fashion.
Distributed C-SLAM approaches~\cite{10321649, doorslam, chang21icra_kimeramulti, arkit} eliminate these dependencies by leveraging peer-to-peer (P2P) connections to exchange sparse feature descriptors judiciously for global PGO to obtain agent poses in a shared map.

\parab{Key Challenge: Local Drift and Coupled Global PGO.}
Existing decentralized C-SLAM systems~\cite{chang21icra_kimeramulti, doorslam, 10321649, d2slam, ddfsam} exchange sparse visual features such as ORB, SIFT, and SURF~\cite{Rublee2011, sift, surf} to recognize common places and estimate relative poses between agents.
These features match well between nearby frames of one camera, but lack 3D geometry, so matching often fails when two agents observe the same region from different viewpoints, yielding few or noisy cross-agent constraints~\cite{younes2017keyframe, taketomi2017visual, c_slam_survey}.
Learned place recognition and feature matching~\cite{netvlad, superglue} improve appearance matching across viewpoints, but still do not recover dense 3D geometry.
Meanwhile, small errors in each agent's frame-to-frame tracking 
accumulate into trajectory drift, which is why prior systems add additional sensors (stereo cameras and calibrated IMUs~\cite{chang21icra_kimeramulti, d2slam}) or offload heavy global optimization to a server~\cite{Schmuck2019, covins-g}.
Finally, all cross-agent constraints feed a single optimization shared by every agent (coupled global PGO), where errors from one agent can spread to all~\cite{c_slam_survey}.
Outlier rejection, 
such as pairwise consistency maximization (PCM)~\cite{pcm, doorslam} and graduated non-convexity (GNC)~\cite{Yang20ral-GNC, chang21icra_kimeramulti}, removes gross errors, but any inaccurate constraint that survives still pulls on every agent's map, leading to high run-to-run variance and map deformation.

\parab{Our Insight: Direct Correspondences for Map Alignment.}
Our key idea is to decouple local trajectory optimization from inter-agent map alignment.
Unlike prior C-SLAM systems~\cite{covins-g, Schmuck2019, chang21icra_kimeramulti, 10321649} that jointly optimize all agents' local trajectories and inter-agent constraints in a single coupled PGO, each \Sysname agent maintains its own local map and directly relocalizes incoming peer keyframes against as many overlapping local observations as possible, refining their poses within its local map. 
Next, because each relocalized keyframe now has an estimated pose in both its owner's coordinate frame and the receiving peer's coordinate frame, multi-agent merging becomes a \textit{direct correspondence formulation}.
This formulation first yields a strong rigid $\mathbf{Sim}(3)$ alignment prior across agents, 
and then initializes a controlled deformable alignment stage that allows trajectories to adjust for residual local drifts, avoiding the severe map distortion of typical cold-started, coupled joint PGO.

This decoupled design is made practical by recent vision foundation models such as MASt3R~\cite{mast3r_eccv24}, which provide strong feed-forward dense 3D reconstruction and visual relocalization priors directly from monocular imagery.
While recent works have leveraged these priors to advance single-agent SLAM~\cite{murai2024_mast3rslam, duisterhof2025mastrsfm, maggio2025vggt-slam}, we observe that they unlock two properties essential for decentralized C-SLAM: low-drift monocular local trajectories (reducing the need for stereo-inertial rigs or heavy global trajectory warping) and high-precision cross-viewpoint relocalization via dense 3D pointmap matching rather than brittle sparse descriptors.
Together, these capabilities turn individual peer-frame relocalizations into reliable direct correspondences for holistic map alignment.

\parab{Contributions.} 
We present \sysname, the first decentralized cooperative SLAM framework that leverages strong 3D reconstruction priors to achieve state-of-the-art global map precision. 
In designing the framework, \sysname makes the following contributions: 
\begin{itemize}[leftmargin=4mm]
    \item A decoupled C-SLAM framework that transforms a complicated global pose graph optimization problem into an elegant map alignment problem with quality correspondences.
    \item A robust relocalization module that leverages feed-forward 3D reconstruction priors to generate only high-precision correspondences between agents' trajectories.
    \item A map-aware selective transmission policy that maximizes bandwidth efficiency while maintaining high precision relocalization.
    \item A real-world prototype with an optimized feature codec, asynchronous pipelining, and memory management to run in real time over Wi-Fi Direct connections.
\end{itemize}

We evaluate \sysname on both public and real-world benchmarks against existing centralized and decentralized baselines. The results show that \sysname can achieve 2.35 to 8.34 cm global map error on the EuRoC~\cite{Michael2016} dataset, achieving 32.3\%--65.7\%  better accuracy over decentralized baselines while matching or surpassing centralized baselines with $2.7\times$-$43.2\times$ lower data transmission. While achieving SoTA results, a real-world \Sysname prototype incurs minimal GPU memory overhead, 0.7 GB, and runs at 8.6 FPS in four-agent groups compared to single-agent runs, and outperforms a commercial baseline by 85.9\% on global map error.

%% file: sections/2_background.tex
\section{Background and Motivation}
\label{sec:background}

\parab{Collaborative Mapping in Mobile Systems.}
The core goal of cooperative SLAM (C-SLAM) is to establish a shared 6-DoF reference frame across multiple agents so their maps and trajectories align accurately.
In mobile and networked systems, existing approaches fall along a spectrum of infrastructure and sensor assumptions.
Centralized edge- or cloud-assisted systems offload heavy map stitching and global optimization to a server, either streaming raw observations for server-side localization (\eg Edge-SLAM~\cite{Ben2022}, SLAM-Share~\cite{dhakal2022slam}) or periodically uploading local sub-maps and keyframes for global merging (\eg SwarmMap~\cite{Jingao2022}, CarMap~\cite{Fawad2020}, COVINS-G~\cite{covins-g}, CCM-SLAM~\cite{Schmuck2019}).
Commercial alternatives (\eg Google Cloud Anchors~\cite{google_cloud_anchors}) reduce payload sizes by hosting sparse cloud anchors, but require a persistent server~connection.


Removing central infrastructure is essential for ad hoc C-SLAM applications such as robot exploration, multi-user XR, and vehicular collaboration, but agents must then exchange map information directly over peer-to-peer (P2P) wireless links with limited, shared bandwidth.
Existing decentralized C-SLAM systems~\cite{freear, chang21icra_kimeramulti, 10321649} exchange sparse features infrequently, trading bandwidth for accuracy. Dense 3D information that would make cross-agent matching more robust is much heavier, often exceeding the bandwidth limit. 
Other alternatives, such as Cappella~\cite{capella}, sidestep visual map sharing altogether by relying on ultra-wideband (UWB) ranging alongside visual-inertial odometry.
Commercial P2P solutions like Apple ARKit~\cite{arkit} incur a heavy upfront transfer before interaction begins and cannot align regions explored beyond the initial transfer.

\noindent\textbf{Limitations of Decentralized C-SLAM.}
Decentralized robotic C-SLAM frameworks (\eg Kimera-Multi~\cite{chang21icra_kimeramulti}, Swarm-SLAM~\cite{10321649}, DOOR-SLAM~\cite{doorslam}) enable continuous ad hoc exploration over P2P links, but face three intertwined bottlenecks for commodity mobile devices:
(1)~\emph{Sensor dependencies:} relying on sparse 2D visual features lacks dense 3D geometric priors, pushing systems to require stereo rigs, IMUs, or LiDAR to maintain metric scale and accurate inter-agent constraints.
(2)~\emph{Coupled PGO scaling and fragility:} as the number of agents and accumulated poses grows, distributed joint PGO becomes increasingly expensive~\cite{tian2021distributed, chang21icra_kimeramulti} and remains sensitive to local drift and outliers across the coupled pose graph.
(3)~\emph{Bandwidth--accuracy tension:} exchanging rich visual or geometric observations to improve cross-agent matching quickly saturates wireless P2P links, whereas overly aggressive sparsification degrades alignment quality.

\parab{3D Reconstruction Priors from Vision Foundation Models.}
Recent 3D vision foundation models such as MASt3R~\cite{mast3r_eccv24} offer a geometric prior for monocular C-SLAM.
Given a pair of monocular RGB images $(I_i, I_j)$, MASt3R first extracts per-image patch tokens using a Vision Transformer (ViT) encoder, and then applies a symmetric cross-attention decoder to regress dense 3D pointmaps (pixel-aligned point clouds) $(X_i, X_j)$, pointmap confidences $(C_i, C_j)$, local feature descriptors $(D_i, D_j)$, and descriptor confidences $(Q_i, Q_j)$ in a shared coordinate frame. Due to ambiguous scale, MASt3R frames have poses defined in the $\mathbf{Sim(3)}$ manifold.
Single-agent systems such as MASt3R-SLAM~\cite{murai2024_mast3rslam} leverage these dense geometric priors for accurate monocular tracking and visual relocalization.
Crucially, because MASt3R's encoder runs independently per keyframe while cross-view geometric matching occurs in the decoder, an agent can repurpose single-agent visual relocalization to be across peers: by transmitting compressed encoded representations of selected keyframes rather than raw sensor data or full 3D maps.
A recipient can directly relocalize those frames into its own monocular map during the decoder step and obtain accurate cross-agent pose correspondences, setting the stage for map alignment.

These priors, however, are built for a single agent: using them across agents requires relocalizing views that a peer captured from a different viewpoint, reconciling maps that each have their own scale and drift, and this process needs to be realized over limited P2P bandwidth (\secref{sec:design}).

%% file: sections/3_design.tex
\section{\Sysname Design}
\label{sec:design}
\subsection{Overview}
\figref{fig:sys_diagram} depicts the end-to-end architecture of \sysname. The local mapping module encapsulates modern \textit{single-agent visual SLAM}, and \sysname adds additional modules to enable cooperative SLAM.
During runtime, a \sysname agent transmits periodic beacons to discover
peer agents. Upon establishing a connection,
\Sysname agents broadcast compressed, encoded keyframes to nearby agents. Received keyframes are denoted as \textit{shadow frames} to differentiate them from the receiver's local keyframes. Concurrently, agents also share \textit{shadow map} messages, lightweight representations of their respective trajectories. Both shadow frame and map messages are used for relocalization and map alignment in a decentralized manner. 
In our implementation, the local mapping reuses the 3D feed-forward reconstruction priors from MASt3R-SLAM~\cite{murai2024_mast3rslam} for visual odometry and local PGO.
We detail \sysname modules below. 

\input{fig_latex/design/sys_design}

\parab{Shadow Frame Relocalization (\secref{sec:reloc}).} This module receives a shadow frame and attempts the process of relocalization, also referred to as \textit{shadow relocalization}.  Each shadow frame proceeds through a candidate frame discovery phase and outlier rejection to ensure that only high-quality shadow frames are used for relocalization in the local map and hence to create inter-agent constraints, which are used for downstream shadow map alignment. 

\parab{Shadow Map Alignment (\secref{sec:align}).} The shadow map alignment module leverages relocalized shadow frames and shadow maps. The shadow map represents the latest known state of a peer's trajectory maintained by the local agent, also referred to as an \textit{ego-agent}. 

With enough shadow  relocalizations, \Sysname can align the received shadow maps with the ego-agent's. Our key insight is that, under a common global frame, a shadow frame and its corresponding local frame in another user's map should occupy the same pose. This correspondence structure enables trajectory alignment through Umeyama alignment~\cite{heidenreich_umeyama} and global PGO.

\parab{Map-aware Selective Sharing (\secref{sec:select}).} After an initial map alignment, an agent is spatially aware of its peers' trajectories with respect to its own. This provides useful context in informing \Sysname on where to send future shadow frames. In map-aware selective sharing, \Sysname jointly targets areas with high map overlap---where relocalization is feasible---while prioritizing regions \emph{within} that overlap that have fewer prior shadow relocalizations. These complementary goals filter out unshared regions while favoring sparsely relocalized areas expands spatial coverage where inter-agent constraints are still limited. This strategy avoids redundant transmissions to areas with many relocalizations, and once spatial coverage is established, subsequent updates can fine-tune the alignment.

\parab{Orchestration (\secref{sec:orch}) and Shadow Cache.} 
To orchestrate shadow map alignment, an agent first sends beacon messages to discover peers in nearby areas before sending their own shadow frames and shadow maps. Successfully relocalized shadow frames are stored in the shadow cache to denote a valid inter-agent constraint. Likewise, received shadow maps are maintained in the shadow cache and are retrieved when performing shadow map alignment. 

\subsection{Shadow Frame Relocalization}
\label{sec:reloc}
Earlier C-SLAM approaches~\cite{Schmuck2021, Schmuck2019, Geneva2020} focus on estimating the relative transforms between frames belonging to different agents during loop closure. In \sysname, we propose using shadow frames relocalized in peers' trajectories. This design choice introduces a strong invariant: after aligning the trajectories in a common global frame, a sender's keyframe and its corresponding shadow frames in peers' trajectories should have the same pose, yielding the identity matrix
$\mathbf{I}\in\mathrm{Sim}(3)$ as the relative transform between these two frames and creating a strong alignment constraint.
%
\figref{fig:shadow_frame_lifecycle} outlines the life cycle of a shadow frame. We detail the steps taken to ensure relocalization quality and its efficacy to C-SLAM.

\input{fig_latex/design/shadow_frame_lifecycle}

\parab{Find Candidate Frames.}\phantomsection\label{para:candidate_frame_discovery} 
Selecting high-quality candidate frames is an integral mechanism for accurate relocalizations of shadow frames. Candidate frames share overlapping views with an incoming shadow frame and are retrieved from the local keyframe cache. 
Single-agent SLAM systems assume stricter retrieval criteria, as incoming frames are consecutively observed in similar perspectives.
However, in multi-agent cases, observations from different perspectives rarely pass these criteria.
%
To overcome this limitation, \Sysname treats the initial retrieved candidate frames as seeds and expands the search space. Since neighboring keyframes are likely to observe similar parts of the scene, we search a local temporal window around each retrieved candidate. Given a window size $w$, \Sysname picks the top $k$ candidates and considers the $w$ preceding and $w$ following keyframes in addition to the initial candidates, forming $k$ expanded candidate pools (\figref{fig:extended_candidate_frame_pool}).
From each pool, \Sysname selects the candidate keyframe $j$ with the highest visual overlap, measured by the symmetric match fraction score $m(i, j) = \frac{1}{2}\left(\frac{|\mathcal{V}_{i \to j}|}{N_i} + \frac{|\mathcal{V}_{j \to i}|}{N_j}\right)$, where $N_i$ and $N_j$ are the total pixel counts of shadow frame $i$ and candidate $j$, and $\mathcal{V}_{i \to j}$ ($\mathcal{V}_{j \to i}$) denotes the set of geometrically valid, high-confidence pixel correspondences derived from their features, pointmaps $X$, and confidences $C$. Each selected candidate must still satisfy $m(i, j) \ge \tau_{\text{match}}$, where $\tau_{\text{match}}$ is the match fraction threshold.

\input{fig_latex/design/extended_candidate_pool}

\figref{fig:extended_candidate_frame_pool} illustrates a representative example of candidate discovery for a shadow frame. The leftmost image is the shadow frame from the EuRoC~\cite{Michael2016} machine hall (MH) dataset, and the middle column consists of the retrieved candidate images, which do not view the industrial storage tanks present in the shadow frame. After extending the candidate pool, the industrial storage tanks are now visible in the final candidate frames in the right column. The final frames also view the same industrial pipes present in the initially retrieved candidate frames. This example supports the idea that 
3D priors
may not always return viable candidates but generally provides a decent initial guess, which necessitates extended windows for discovering better candidates.

\parab{Shadow Relocalization.}\phantomsection\label{para:shadow_reloc} After finding the best candidate frames for the shadow frame, \Sysname proceeds to relocalize the shadow frame through 
local PGO. To initialize the optimization, the shadow frame inherits the pose of the candidate with the highest match fraction score with the shadow frame. {\em Factor edges} are then drawn from the candidate frames to the shadow frame to constrain the shadow frame's pose. 
Local PGO
runs a second-order Gauss-Newton optimization~\cite{graph_slam_tutorial}, formulated as:
\begin{equation}
\{\mathbf{T}_i^\star\}_{i\in\mathcal V}
=
\operatorname*{arg\,min}_{\{\mathbf{T}_i\}_{i\in\mathcal V}}
\sum_{(i,j)\in\mathcal E}
r_{i,j}(\mathbf{T}_i,\mathbf{T}_j).
\end{equation}
where $r_{i,j}$ is the residual between keyframe $i$ and $j$ where a factor edge exists in edge list $\mathcal{E}$. If camera intrinsics $K$ are available, $r_{i,j}$ minimizes the pixel reprojection error between frames given their $\mathbf{Sim(3)}$ poses $\mathbf{T}_i$ and $\mathbf{T}_j$. If no calibration information is provided, $r_{i,j}$ minimizes the ray projection error between frames.  Solving for this Gauss-Newton formulation yields the optimized $\mathbf{Sim(3)}$ poses for \Sysname's keyframes. The shadow frames' poses are optimized alongside the local map in these local PGO updates, independent of downstream map alignment.


\parae{Admission Control.}
Not all shadow frames are accurate, necessitating a rejection guard to filter out harmful relocalizations. One failure is when the iterative Gauss-Newton optimization fails and converges on a zero-update, \ie the shadow frame's pose retains its seed pose from the candidate frame. This failure can be attributed to the numerical instability in the underlying Cholesky factorization~\cite{graph_slam_tutorial} and can be mitigated by dampening the optimization with small constants. However, this mitigation is not always effective. While standard damping generally suffices, shadow-frame relocalization introduces potential false-positive matches that require explicit handling. The final shadow frame pose can become undefined or infinite, or the last optimization update is larger than the first, indicating divergence. \Sysname's rejection policy that handles these divergence cases is denoted as the \textit{step guard}. 

The second case for rejection is when the optimization does converge but results in a pose that drifts far away from the seed pose. A correct relocalization should place the shadow frame within view of the candidate frame, so its distance from the seed pose should be reasonable. Deciding the maximum acceptable distance is not trivial because \Sysname's monocular sensing results in each agent's map having an arbitrary scale. To address this, we estimate the drift relative to the map by leveraging the depth from the candidate frame's 
pointmap, computed as the median distance of its points from the camera, expressed in the map's scale. This filter rejects a relocalization whose pose moved an order of magnitude of the pointmap's depth from its seed pose. We denote this as the \textit{depth guard}. Because the depth guard is relative to the observed scene, it adapts to each agent's map scale and needs no per-environment tuning. 
Finally, when a shadow frame passes both step and depth guards, the shadow frame is admitted into the system.

For near-miss frames that fall below strict acceptance yet retain partial geometric support, \Sysname also extracts an isolated, down-weighted pose constraint exclusively for downstream map alignment without perturbing the local map (\appref{app:weak_reloc}).



\parae{Relocalization Reattempts.}
If a shadow relocalization fails, 
it could be the case that the receiver has not seen the scene yet. 
Therefore, \sysname keeps the shadow frame in a \textit{retry buffer} for later attempts. 
When a new local keyframe is added, we score the buffered shadow frames against it with the same match fraction scoring used for candidate discovery. A shadow localization is re-attempted only if its score passes $\tau_{match}$ and is higher than its best match fraction score against local keyframes in its previous attempt(s). This suggests that the map now contains another location that matches the shadow frame well. The re-attempt runs the unchanged relocalization pipeline, including top-$k$ candidate retrieval and strict match verification, with the new local keyframe now its strongest candidate. 
At most one shadow relocalization is re-attempted per new local keyframe. A buffered shadow frame is removed upon success, after a fixed number of triggered re-attempts fail the relocalization pipeline, or via eviction when the \textit{retry buffer} reaches capacity. In the capacity case, the match fraction score is used to find and evict a redundant shadow frame. 


\subsection{Shadow Map Alignment} 
\label{sec:align}
\figref{fig:map_alignment} illustrates the map alignment process.
Each accepted relocalization (\secref{sec:reloc}) pairs a peer's keyframe with its shadow frame (left).
Because both are constrained by the identity $\mathbf{Sim(3)}$ invariant, aligning the two maps should bring every pair to a single point (right).
These known one-to-one correspondences reduce map alignment to registration. \sysname first estimates a Sim(3) transform between the two maps in closed form with Umeyama alignment~\cite{heidenreich_umeyama}. Umeyama alignment, however, treats every pair as equally correct and keeps each map rigid. \sysname therefore refines its result in two stages of PGO: joint alignment down-weights inaccurate pairs while keeping each map rigid, and deformable alignment then corrects drift and scale within each map.

\input{fig_latex/design/map_alignment}

\parab{Initial Alignment.} Given the correspondences between the original local keyframes' poses $\mathbf{T}_a$ and a receiver's shadow frames with poses $\mathbf{T}_b$, the $\mathbf{Sim(3)}$ relative transform can be calculated by 
estimating a similarity transformation $\mathbf{T}_{a}^b\in\mathrm{Sim}(3)$ between the peer and the ego-agent. This transform $\mathbf{T}_{a}^{b}$ aligns the positions of the ego-agent's local keyframes with the positions of their corresponding shadow frames observed in peer trajectories.
\begin{equation}
\mathbf{T}_{a}^{b}
=
\arg\min_{\substack{
s,\mathbf{R},\mathbf{t}\\
\mathbf{R}\in SO(3)
}}
\sum_{k=1}^{N}
\left\|
\mathbf{q}_k -
\left(s\mathbf{R}\mathbf{p}_k+\mathbf{t}\right)
\right\|_2^2,
\label{eq:umeyama_alignment}
\end{equation}
where $s \in \mathbb{R}^+$ is the scale, $\mathbf{R} \in SO(3)$ and $\mathbf{t} \in \mathbb{R}^3$ form the transformation $\mathbf{T}_a^b = [s\mathbf{R} \; \mathbf{t}]$, and $\{\mathbf{p}_k\}_{k=1}^N$ and $\{\mathbf{q}_k\}_{k=1}^N$ represent the 3D position vectors derived from the keyframe and shadow frame poses $\mathbf{T}_a$ and $\mathbf{T}_b$, respectively. We leverage this formulation, Umeyama alignment~\cite{heidenreich_umeyama},
to obtain $\mathbf{T}_{a}^{b}$, to place all agents' maps in a common frame. Correspondences are \emph{pooled} bidirectionally from shadow frames relocalized in both the ego and peer maps, pairing each shadow frame with its original keyframe.

\parab{Pose Graph Optimization.} Following Umeyama alignment, PGO serves as another opportunity to refine the agents' map alignment, which we perform in two stages. 

\parae{$\bullet$ Joint alignment} refines Umeyama alignment's $\mathbf{Sim(3)}$ transforms. In \figref{fig:factor_graph_formulation}, we illustrate the first stage in the 2-agent case: a sparse factor graph where pose variables either belong to \textit{received} shadow frames or \textit{local} frames that correspond to shadow frames successfully relocalized in other agents' maps. Intra-agent constraints are drawn as horizontal lines in Figure~\ref{fig:factor_graph_formulation} between the local frames and shadow frames in each trajectory, keeping all maps rigid. Finally, inter-agent constraints are drawn as vertical lines between the local frames from one agent's trajectory and corresponding shadow frames in a peer agent's trajectory. 
For the sparse factor graph formulation, we use robust Levenberg-Marquardt optimization~\cite{Mor1978}, where the inter-agent constraint's residual is:
\begin{equation}
\mathbf{r}^{a\rightarrow b} = \log_{\mathrm{Sim}(3)}\!\left( \left(\mathbf{T}_b\right)^{-1} \mathbf{T}_a^b \mathbf{T}_a \right) \in \mathbb{R}^7,
\end{equation}
 where $\mathbf{r}^{a\rightarrow b}$ is the residual cost in Lie algebra form. Minimizing a Cauchy-weighted cost over these residuals down-weights inaccurate constraints and optimizes for $\mathbf{T}_a^b$, the relative transform from agent A to agent B (details in \appref{app:gpgo}).

\input{fig_latex/design/factor_graph_formulation}

\parae{$\bullet$ Deformable alignment} addresses the remaining accumulated drift in pose and scale present in each agent's map. In this stage, we treat every keyframe pose as an optimization variable, allowing each agent's map to \textit{deform} as needed. For each pair of connected keyframes $i$ and $j$ belonging to agent $a$, an intra-agent residual is constructed from the measured relative transform
\begin{equation}
\mathbf{Z}_{ji}^a = \left(\mathbf{T}_j^a\right)^{-1} \mathbf{T}_i^a,
\end{equation}
where $\mathbf{T}^{a}_{i}$ and $\mathbf{T}^{a}_{j}$ are the original keyframe poses. During optimization, these poses are adjusted through minimizing
\begin{equation}
\mathbf{r}_{ji}^a = \log_{\mathrm{Sim}(3)}\!\left( \left(\mathbf{Z}_{ji}^a\right)^{-1} \left(\mathbf{T}_j^a\right)^{-1} \mathbf{T}_i^a \right)
\end{equation}
and ensure that each agent's trajectory retains its shape under PGO. 
Inter-agent constraints link each local keyframe $i$ in Agent $a$'s map to the candidate keyframe(s) $c$ in Agent $b$'s map that successfully relocalized its shadow frame (\S3.2), giving up to $k$ constraints per keyframe. Because Agent $a$'s keyframe $i$ and its shadow frame in Agent $b$ represent the same pose, the relative transform $\mathbf{Z}_{a,i}^{b,c}$ measured between the shadow frame and candidate frame $c$ during relocalization directly constrains the poses $\mathbf{T}_i^a$ and $\mathbf{T}_c^b$:
\begin{equation}
\mathbf{r}_{a,i}^{b,c} = \log_{\mathrm{Sim}(3)}\!\left( \left(\mathbf{Z}_{a,i}^{b,c}\right)^{-1} \left(\mathbf{T}_c^b\right)^{-1} \mathbf{T}_i^a \right).
\end{equation}
Initialized from the rigid alignment prior, deformable alignment uses robust Levenberg-Marquardt optimization to absorb residual drift and scale differences across the aligned trajectories.

\subsection{Map-aware Selective Sharing} 
\label{sec:select}
The map alignment quality depends on the distribution of shadow relocalizations. Areas with minimal amounts of shadow relocalizations with overlapping views should be prioritized. To optimize this distribution, \Sysname attaches successful relocalization frames' IDs in a beacon message, so that peer agents are aware of the poses of those successful relocalizations.

Given these poses and the current peer-to-ego alignment, \Sysname selects which local candidate keyframe to share next using a geometric view-overlap formulation.
To estimate overlap, for each unsent local keyframe, \Sysname projects sampled 3D points from the candidate's confidence-weighted pointmap into every aligned peer keyframe.
Each projected point's visibility is scored by three geometric factors: whether it projects in front of the peer keyframe and within its image bounds, the depth ratio between the two viewpoints (penalizing difference in scale), and the cosine alignment between the two cameras' viewing rays to that point.
A candidate's \emph{predicted overlap} is then defined as its confidence-weighted visibility under the best single peer view (because relocalization matches a shadow frame against a single peer keyframe and its local neighborhood).

To avoid redundant transmissions in high-overlapping areas, \Sysname also estimates which of the candidate's 3D points are already visible from sent shadow frames that the peer previously relocalized.
Aggregating visibility across these views yields the portion of the candidate's view already covered in the peer's map, and restricting its predicted overlap to the remaining uncovered points gives its \emph{novel overlap}.
\Sysname selects the candidate with the highest novel overlap and transmits it only when its novel overlap exceeds its already-covered overlap; otherwise, transmission is skipped for that cycle.

\parab{Peer Chaining.} Map-aware selective sharing assumes that an agent is already aware of the relative transform from the peer's trajectory to itself. In cases with at least three agents, denoted as agents A, B, and C, agent A may have only computed its relative transform to agent B but not to agent C, preventing map-aware selective sharing. However, if agent B has aligned with agent C, then we have the opportunity for peer chaining. Let $\mathbf{T}_a^b$ be the alignment transform between agent A and B, and let $\mathbf{T}_b^c$ be the alignment transform between agent B and C. These two transforms can be chained as $\mathbf{T}_a^c = \mathbf{T}_b^c \times \mathbf{T}_a^b$, allowing selective map sharing between agents A and C. Because composing uncertain relative 3D transformations accumulates rotation, translation, and scale error with each hop~\cite{barfoot2014associating, smith1987estimating}, \Sysname restricts transitive peer chaining to at most a single intermediate agent to bound alignment drift. Nevertheless, selective sharing provides the freedom to optimize shadow frame sending without explicit alignment between agents.

\subsection{Shadow Cache and Orchestration} 
\label{sec:orch}
In the distributed scenarios of interest, it is important to establish coordination among the multiple agents to scale up the above-mentioned pair-wise map alignment to all users in the vicinity. Therefore, \sysname devises a beacon and orchestration mechanism to manage the transmission. 


Related work has used mmWave~\cite{proxlink} and ultra-wide-band (UWB)~\cite{capella} for beaconing. \sysname uses a simple wireless message 
to formulate an implicit handshake and establishing a connection.
Specifically, if an agent receives a beacon from a peer, the assumption is that there is at least a chance that these two users can hear each other. As shown in \figref{fig:msg_format}, beacon messages include the necessary information on how to establish a connection through the provided host address. Optionally, agents can share which agents are their current peers. \textit{Success IDs} correspond to the frame IDs of successful shadow frames (\secref{sec:select}) to help facilitate the selective sharing without the need for infrastructure to help coordinate across multiple agents. 

\input{fig_latex/design/msgs}

\figref{fig:msg_format} also depicts the shadow map messages. They contain up-to-date information of each agent's trajectories. The $\mathcal{T}_W^C$ data field stores the $\mathbf{Sim(3)}$ poses for the keyframes that make up a user's trajectory. The factor edges data field, denoted as edge indices I and J,  provide information on reconstructing the factor edges between keyframes. Upon reception, shadow map messages are stored in the shadow cache and are retrieved when needed for shadow map alignment.

Finally, \figref{fig:msg_format} shows the packaged data in shadow frames. To save bandwidth, \Sysname only packages 
encoded information, 
\eg features, and positional encoding.  Intrinsics are included if made available to \Sysname. The keyframe's pose $\mathbf{T}$ is omitted during sending since the receiver will assign a new pose upon successful shadow relocalization. Optionally, timestamps can be transmitted.
Upon receipt, the receiver completes decoding the shadow frame.  Once a shadow frame is successfully relocalized, \Sysname stores the shadow frame as a valid inter-agent constraint in the shadow cache. With enough shadow frames, \Sysname can then orchestrate the downstream map alignment (\secref{sec:align}) and selective sharing (\secref{sec:select}) of shadow frames. 

\parab{Bandwidth Efficiency.}
\label{sec:bandwidth} 
\Sysname intends to be bandwidth efficient. However, encoded 
visual feature tokens
are the heaviest component to transmit. For example, a resized $320 \times 512$ EuRoC~\cite{Michael2016} image will produce 640 tokens with a dimension size of 1024, amounting to 2.62 megabytes (MB). To lower the transmission requirements, we  turn to finite-scalar quantization (FSQ). 



Vector quantization can be performed with a small multi-layer perceptron (MLP) through FSQ. Each MASt3R encoder token $\mathbf{f} \in \mathbb{R}^{1024}$ is mapped by an MLP encoder to a latent vector of $D$ dimensions. Each dimension is bounded and rounded to one of $L$ levels, so every token becomes $D$ integer codes on a fixed grid, at a cost of $D\log_2 L$ bits. Unlike codebook-based vector quantization, FSQ needs no learned codebook: the grid is fixed, and gradients pass through the rounding with a straight-through estimator. An MLP decoder maps the quantized latent back to a reconstructed token $\hat{\mathbf{f}}$. We use $D = 64$ and $L = 8$, i.e. 192 bits per token. FSQ is typically trained with a reconstruction objective alone,
$$\mathcal{L}_{recon} = \lVert \tilde{\mathbf{f}} - \tilde{\hat{\mathbf{f}}} \rVert_2^2 + \bigl(1 - \cos(\mathbf{f}, \hat{\mathbf{f}})\bigr),$$
where $\tilde{\cdot}$ denotes features standardized per dimension. In practice, we find this objective insufficient. Tokens that reconstruct well on average can still lose the information that MASt3R's retrieval and matching rely on. We therefore add two additional objectives that pass the original and reconstructed tokens through frozen MASt3R components and penalize any disagreement. The retrieval term $\mathcal{L}_{\text{ret}}$ applies MASt3R's retrieval head to both and matches their whitened retrieval descriptors and the attention weights that select which tokens are used for retrieval. The distillation term $\mathcal{L}_{\text{dist}}$ decodes pairs of frames with MASt3R's decoder from both the original and the reconstructed tokens, and matches the resulting pointmaps, descriptors and their confidences. The final objective is then: 
$$\mathcal{L} = \mathcal{L}_{recon} + \lambda_{\text{ret}}\,\mathcal{L}_{\text{ret}} + \lambda_{\text{dist}}\,\mathcal{L}_{\text{dist}},$$
where $\lambda_{\text{ret}}$ and $\lambda_{\text{dist}}$ weight the two terms; we set both to 0.5. The second term keeps a shadow frame retrievable by its peer, and the third keeps it matchable for relocalization. FSQ thus compresses each token from 1024 floating-point values to 192 bits, a reduction of over $100\times$ relative to the original size while preserving fidelity. 

%% file: fig_latex/design/sys_design.tex
\begin{figure}
    \centering
    \includegraphics[width=\linewidth]{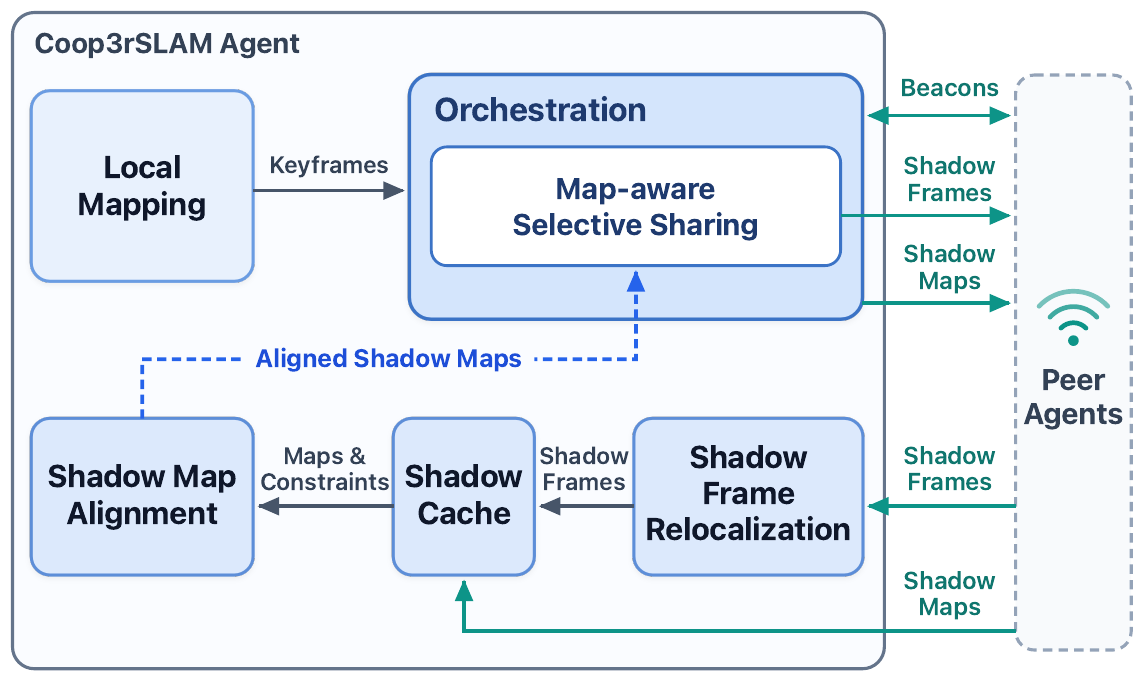}
    \vspace{-4mm}
    \caption{\Sysname System Architecture. From \textit{Local Mapping}, \textit{Orchestration} exchanges periodic beacons with peer agents for discovery and coordinates outgoing \textit{Shadow Maps} and selectively shared \textit{Shadow Frames}. Incoming shadow frames undergo \textit{Shadow Frame Relocalization} in the local frame and are stored in the \textit{Shadow Cache}. \textit{Shadow Map Alignment} uses cached shadow frames as constraints to align peer shadow maps into a unified reference frame, feeding the resulting \textit{Aligned Shadow Maps} back to inform future \textit{Map-aware Selective Sharing} within \textit{Orchestration}.}
    \label{fig:sys_diagram}
    \vspace{-2mm}
\end{figure}


%% file: fig_latex/design/shadow_frame_lifecycle.tex
\begin{figure}[!bhtp]
    \centering
    \vspace{-2mm}
    \includegraphics[width=\linewidth]{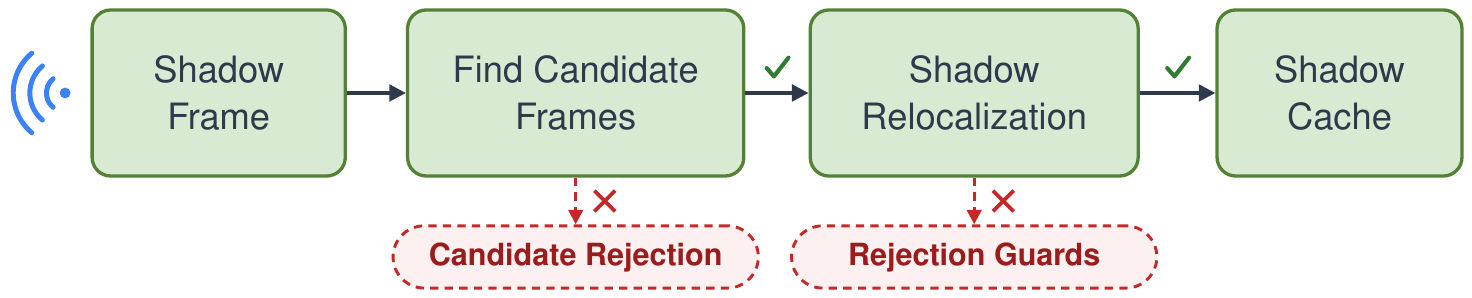}
    \vspace{-4mm}
    \caption{Shadow Frame Lifecycle}
    \label{fig:shadow_frame_lifecycle}
    \vspace{-4mm}
\end{figure}

%% file: fig_latex/design/extended_candidate_pool.tex
\begin{figure}
    \centering
    \includegraphics[width=\linewidth]{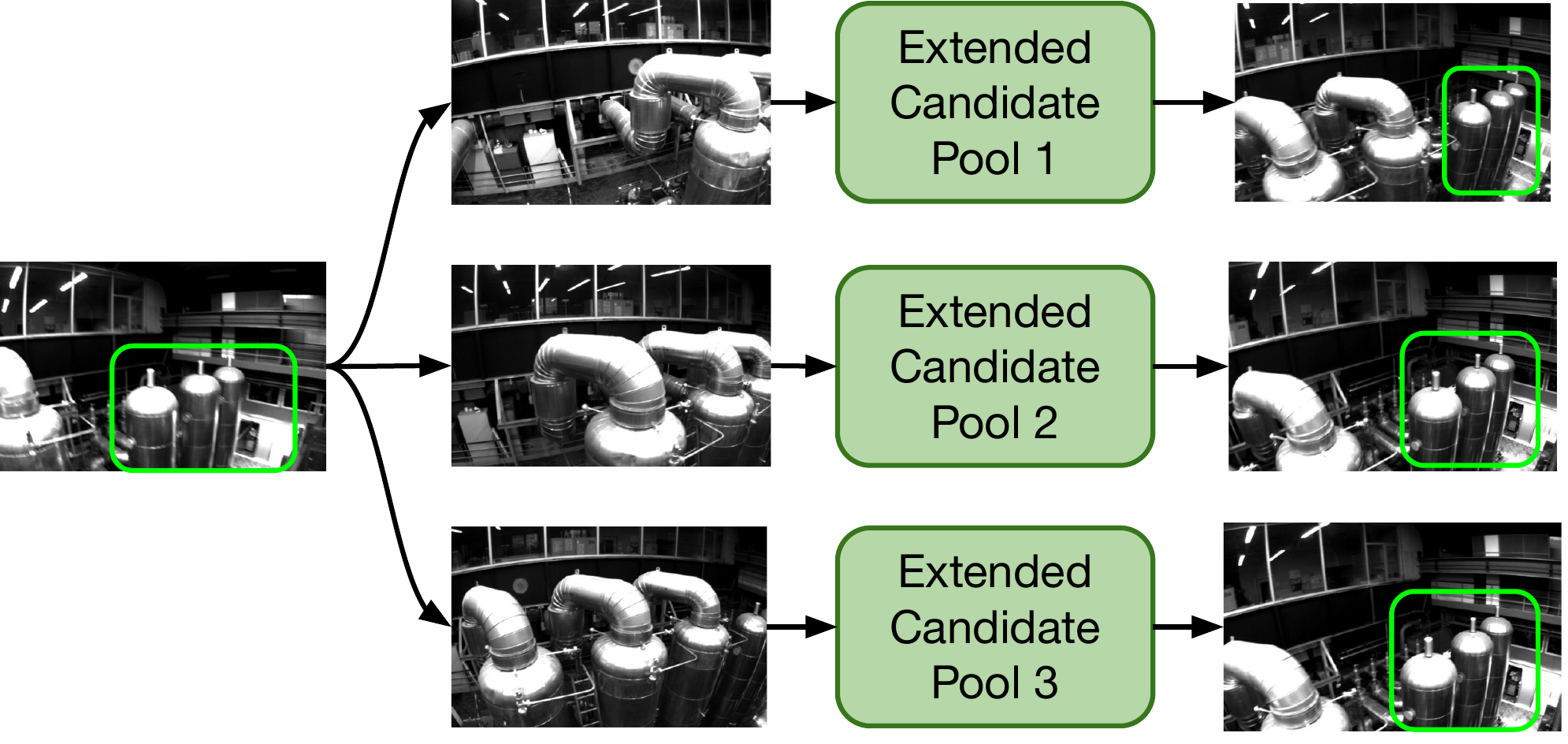}
    \vspace{-4mm}
    \caption{Extended Candidate Frame Pool Example. Industrial tanks seen in the shadow frame are also viewable after extending the candidate frame pools, increasing the success rate for relocalization.}
    \label{fig:extended_candidate_frame_pool}
    \vspace{-2mm}
\end{figure}

%% file: fig_latex/design/map_alignment.tex
\begin{figure}
    \centering
    \includegraphics[width=0.9\linewidth]{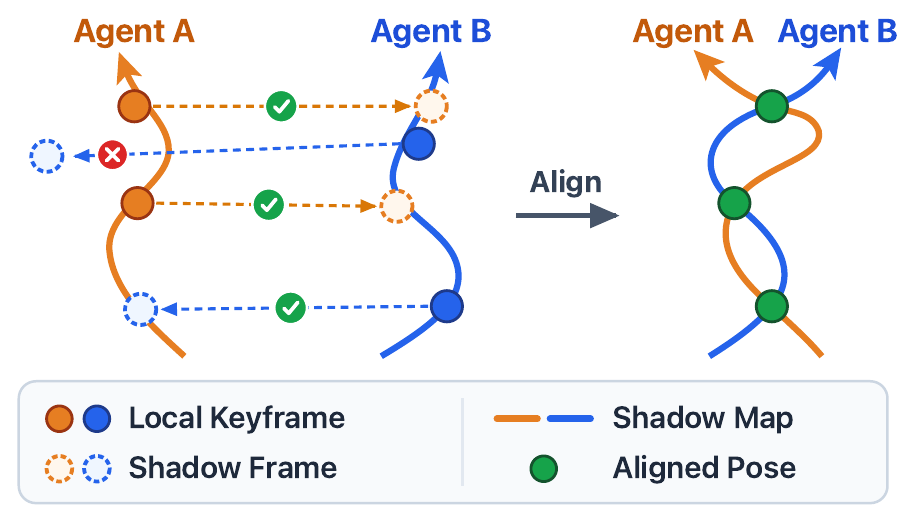}
    \vspace{-4mm}
    \caption{Shadow Frame Relocalization and Map Alignment. 
    \textit{Left:} Each agent's keyframe (dark) is \emph{relocalized} as a shadow frame (light) in the peer's map; dashed arrows link each pair. Accepted pairs (\checkmark) become correspondences, and failed relocalizations ($\times$) are dropped. \textit{Right:} \emph{Aligning} the two maps brings each keyframe and its shadow frame to the same pose (green), merging the trajectories into one frame.}
    \label{fig:map_alignment}
    \vspace{-4mm}
\end{figure}


%% file: fig_latex/design/factor_graph_formulation.tex
\begin{figure}
    \vspace{-4mm}
    \centering
    \includegraphics[width=0.95\linewidth]{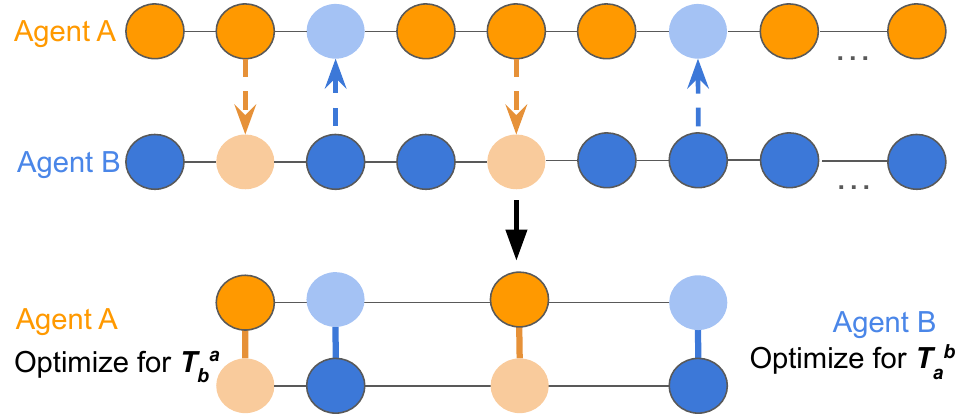}
    \caption{Sparse Factor Graph for Shadow Map Alignment. Inter-agent constraints are created based on local keyframes (darker circles) and shadow relocalizations (lighter circles) to create a sparse graph to solve for the initial relative transform between agents.}
    \label{fig:factor_graph_formulation}
\end{figure}

%% file: fig_latex/design/msgs.tex
\begin{figure}
    \centering
    \includegraphics[width=0.95\linewidth]{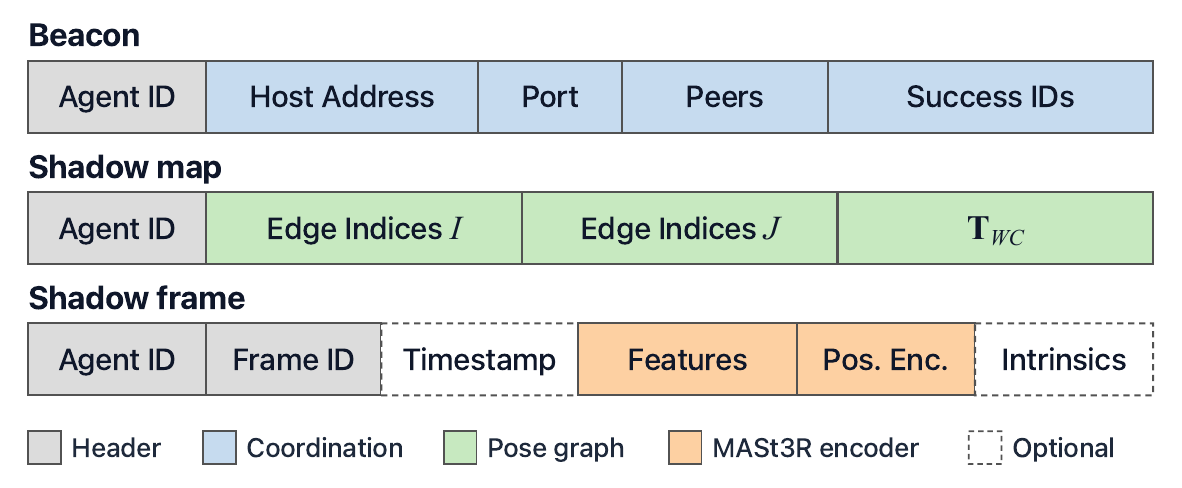}
    \vspace{-4mm}
    \caption{Beacon, Shadow Map, and Shadow Frame Messages}
    \label{fig:msg_format}
    \vspace{-2mm}
\end{figure}

%% file: sections/4_eval.tex
\section{Implementation}
\label{sec:eval}
\Sysname is implemented in Python and C++/CUDA as a single-process, multi-threaded application with dedicated threads for tracking, backend local optimization, peer communication, and asynchronous multi-agent alignment. Local map optimization is implemented in custom CUDA/C++ extensions for MASt3R-related operations, \eg geometric matching, Gauss-Newton optimization, while GTSAM~\cite{Dellaert26zenodo_GTSAM_4_3} handles the multi-agent PGO. 
For real-time inference, all MASt3R components are compiled into fixed shape TensorRT engines with fixed address CUDA Graph replay. The ViT encoder and cross-attention decoder run in FP16 while the dense prediction heads use mixed-precision (FP16/TF32) compute with FP32 I/O, and the retrieval head runs in FP32 to preserve 3D pointmap and retrieval accuracy.
For inter-agent communication, \Sysname compresses each 1024-D encoder token to 192 bits ($64$ dimensions, $8$ levels) via an FSQ autoencoder trained on indoor~\cite{dai2017scannet, yeshwanth2023scannet++} and outdoor~\cite{kitti, Sun_2020_CVPR, nuscene, CooperScene} datasets, reducing each shadow frame to $\sim$19\,KB. For shadow relocalization, \Sysname uses an extended window $w=3$ to find useful candidates for relocalization. $k=3$ for top-$k$ candidate retrieval and the match fraction threshold $\tau_{\text{match}}=0.3$ are inherited from MASt3R-SLAM.
In our infrastructure-less setup, agents connect directly over 5\,GHz Wi-Fi Direct (one Group Owner and peer clients managed via \texttt{wpa\_supplicant}), exchanging lightweight beacons over UDP and shadow frames and factor graph updates over persistent WebSockets. Each agent's clock is synchronized through the NTP protocol.

\section{Evaluation}
\label{sec:eval}
In this section, we first describe the setup, then evaluate the end-to-end \Sysname system in terms of localization accuracy with respect to existing approaches. Then we dive deeper into each component to analyze the sensitivity of each design choice and its contribution. Finally, we report overall system performance metrics such as bandwidth and GPU memory usage.

\subsection{Experimental Setup}

\parab{Public Dataset.} For accuracy evaluation, we evaluate \Sysname in a two-agent and four-agent configuration on EuRoC~\cite{Michael2016} machine hall (MH) trajectories. Pairs of trajectories represent different agents: MH12 denotes a pair of agents running on MH01 and MH02 trajectories, and MH45 denotes a pair of agents running on MH04 and MH05. Four-agent configurations follow a similar naming scheme, \eg MH1234 denotes four agents running MH01, MH02, MH03, and MH04 respectively. 

\input{fig_latex/evaluations/arcore_data}
\input{fig_latex/evaluations/real_world_prototype}
\parab{Real-World Benchmarks.} We also provide two real-world benchmarks with a focus on multiple AR users: \textit{ARCore} for more accuracy comparisons and \textit{Office} for system evaluation. \textit{ARCore} is collected on Pixel 10 phones under three representative AR-user motion patterns~\cite{huang2024replayar,hu2025xr}, shown in ~\figref{fig:case1} in our motion capture studio. 
The forward-and-backward trajectory (\emph{f}) has the user walking away from and returning to the origin. The circle trajectory (\emph{c}) has the user move around the room with the camera facing outward. The more challenging long-horizon trajectory (\emph{l}) features moving in a circle before temporarily leaving the area and re-entering, creating a temporary loss of visual overlap and larger accumulated drift. In these trajectories, the phone records camera and IMU traces. We evaluate three agents (one leader, two peers), and \emph{x} + \emph{y} + \emph{z} denotes each agent's respective trajectory. Ground truth pose is collected using an 8-camera Vicon motion capture system. 
The second benchmark, \textit{Office}, is a case study where users can move arbitrarily in the office (\figref{fig:real_world_prototype}). We use this benchmark to test the feasibility of real-world deployment with up to four users.
\input{fig_latex/evaluations/e2e_results_v2}

\parab{Baselines.} On the EuRoC dataset, \Sysname is benchmarked against both centralized (CarMap~\cite{Fawad2020}, COVINS-G~\cite{covins-g}) and decentralized  (Swarm-SLAM~\cite{10321649}, Kimera-Multi~\cite{chang21icra_kimeramulti}) baselines. CarMap uses an ORB-feature detector~\cite{Rublee2011} as its frontend and assumes a local copy of the global map. It then detects and shares only the map differences of a segment to the cloud. COVINS-G proposes a generic backend algorithm to align trajectories for systems running visual and visual-inertial odometry. Swarm-SLAM is a distributed method based on a traditional SLAM pipeline and exchanges information such as descriptors, inter-agent loop closures, and map information. Kimera-Multi is a decentralized SLAM system that uses heuristics to robustly filter poor inter-agent constraints before the final alignment. All baselines use stereo and/or IMU sensors. 


For the \textit{ARCore} benchmark, we compare \Sysname with the Cloud Anchor application~\cite{google_cloud_anchors}, a centralized, monocular + IMU solution based on Google's Android ARCore SDK. Its use of spatial anchors serves a similar purpose to \Sysname's shadow relocalizations.
A leader agent places a spatial anchor, and peer agents relocalize with respect to the spatial anchor to align themselves in a common global frame with the leader agent. 
During evaluation, the Cloud Anchor application hosts an anchor from the recorded scene and later resolves it to recover the device pose relative to the shared anchor. 

\parab{Metrics.} The main objective of \Sysname is accurate alignment between each agent's trajectory.
We evaluate all baselines' accuracies by reporting the absolute trajectory error (ATE) in the root mean squared error (RMSE) form: 
\begin{equation}
    e_{A T E} = \sqrt{\frac{1}{K} \sum_{k=1}^K\left\|\mathbf{x}_{k} \boxminus \hat{\mathbf{x}}_{k}^{+}\right\|_2^2}
    \label{eq:ATE}
\end{equation}
where, $\mathbf{x}_{k}$ is the ground truth pose, $\hat{\mathbf{x}}_{k}^{+}$ is the aligned estimated trajectory pose, and $K$ denotes the number of poses/keyframes. 
To evaluate the aligned trajectories, we concatenate them to form a combined map across all agents and then follow standard monocular and stereo SLAM evaluation.


\parab{Methodology.}
We evaluate \Sysname against both decentralized and centralized baselines, reporting the mean and standard deviation of ATE across multiple runs for each trajectory combination. Camera intrinsics and distortion coefficients are provided to each agent. On trace-driven experiments, we run \Sysname on desktops using RTX 4090 GPU with 24 GB of memory. For real-world experiments, we run \Sysname on commercial laptops using RTX 4060 GPUs with 8 GB of memory. XR headsets or RealSense cameras are connected to these laptops over serial and stream sensor data for \Sysname to process.

\subsection{End-to-End Performance}

\input{fig_latex/evaluations/all_baselines_e2e_traj}

\parab{EuRoC Quantitative Results.}
\tabref{tab:e2e_results_v2} shows the results for all the baselines on the EuRoC dataset. Each instance runs five times on the EuRoC configurations. \Sysname, being a distributed approach, achieves an average ATE  of 5.80 cm, competitive with the centralized baseline COVINS-G (Stereo) at 6.71 cm, while outperforming other baselines by a large margin. 
In the meantime, \Sysname transmits on average only 1.73 MB each run, less than 20\% of that of Swarm-SLAM and 2--6\% of centralized baselines. 
On specific sequence combinations, \Sysname achieves the \textit{lowest ATE among all distributed baselines} on all sequences, and outperforms centralized baselines on MH12, MH1245, and MH1345 at 2.35, 6.16, and 6.17 cm respectively. 
On MH1235 configuration, COVINS-G (Mono + IMU) achieves the lowest error at 5.30 cm, but \Sysname has an almost identical error at 5.33 cm with smaller error bounds. In fact, \Sysname has almost deterministic performance with the \textit{lowest standard deviations} in ATE in all run configurations except for MH1235. \Sysname's lower standard deviations in ATE can be attributed to selective sharing, which ensures that inter-agent constraints are consistently distributed across each run.

\input{fig_latex/evaluations/arcore_eval}
\parab{ARCore Quantitative Results.} In \tabref{tab:arcore_results}, \Sysname comprehensively outperforms the Cloud Anchor app in all seven trajectory combinations, reducing average ATE from 36.9\,cm to 5.2\,cm---an 85.9\% error reduction (ranging from 74.2\% on \textit{c}+\textit{c}+\textit{l} to 93.3\% on \textit{c}+\textit{f}+\textit{f}).
\Sysname achieves its lowest error on \textit{c}+\textit{c}+\textit{f} (2.7\,cm) and \textit{c}+\textit{f}+\textit{f} (4.4\,cm), while maintaining consistent accuracy (5.6--6.5\,cm) in the longer combinations (\textit{c}+\textit{c}+\textit{l}, \textit{c}+\textit{f}+\textit{l}, \textit{c}+\textit{l}+\textit{l}, \textit{f}+\textit{l}+\textit{l}, and \textit{f}+\textit{f}+\textit{l}). The results demonstrate that \Sysname, a decentralized monocular-only system, is competitive with a commercial solution relying on visual-inertial odometry and cloud infrastructure.

\parab{Qualitative Results.}
\figref{fig:all_methods_traj_comparison} provides a qualitative visualization of aligned MH1245 trajectories. \Sysname's alignment matches those from the COVINS-G variants, reflecting their lower error. In contrast, the decentralized baselines and CarMap have noticeable misalignment, reflecting their higher error. Overall, \Sysname achieves similar if not better alignment compared to centralized solutions and achieves noticeably better alignment compared to decentralized solutions.

\input{fig_latex/evaluations/ablation_table}

\subsection{Ablation Studies}
Each of \Sysname's design choices contributes towards effectively using shadow relocalizations for aligning multiple agents' map. To demonstrate the effect of these design choices, we provide an ablation study starting with the full \Sysname and gradually remove each design component one by one,
observing their impact on ATE and success rate. 
\tabref{tab:ablation} shows the result where each ablation runs three times on the four-agent EuRoC configurations, totaling 12 agents. Here, success rate is defined as the percentage of successful agent evaluations across each configuration's three runs; a 100\% score indicates that all 12 agents successfully aligned the four agents in their respective maps.

We first ablate the alignment stages. Disabling \textit{joint alignment} tests whether refining the $\mathrm{Sim}(3)$ transform improves subsequent \textit{deformable alignment}. Disabling deformable alignment as well leaves Umeyama as the sole alignment strategy. The \textit{pooling} ablation then restricts Umeyama to inter-agent constraints derived from received shadow relocalizations, excluding those obtained from peer maps. The remaining configurations examine how \Sysname obtains and uses shadow relocalizations. The \textit{selective sharing} ablation tests the effect of their spatial distribution across peer maps, while the \textit{reattempts} ablation measures the benefit of recovering additional relocalizations through retries. Disabling the \textit{rejection guards} tests sensitivity to errors in the relocalization solver. We ablate \textit{damping} separately from the guards to examine its role when the \textit{extended window} is enabled.

\tabref{tab:ablation} reports the combined-map ATE and success rate for each ablation. The full \Sysname configuration achieves the lowest ATE on all four sequence combinations and produces a complete combined map in every trial. The effects of removing individual components vary across sequence combinations. Without joint alignment, ATE increases on all four combinations, indicating that refining the $\mathrm{Sim}(3)$ transform benefits the subsequent deformable alignment stage. The configuration without deformable alignment also yields higher errors than the full system. Removing pooling has a particularly large effect on MH1245, where ATE reaches 47.49~cm, even though all trials still produce a complete map. Selective sharing is the first ablation in the table to reduce map completion success rate. On MH1245, the success rate drops from 100\% to 41.7\%. Without shadow relocalization reattempts, ATE  exceeds 30~cm on all four sequence combinations. Removing the rejection guards raises ATE  to 100.76~cm on MH2345, suggesting that poor relocalizations can degrade map alignment. With the extended window enabled, removing damping raises the MH2345 error to 265.23~cm. Removing the extended window yields the lowest success rates in the table, ranging from 16.7\% to 25.0\% across the four combinations.

\subsection{Individual Components}

\input{fig_latex/evaluations/shadow_relocalization_accuracy}
\input{fig_latex/evaluations/relocalizations_viz}
\parab{Shadow Relocalizations.} 
For shadow relocalizations to be useful for the downstream map alignment, their relocalizations must be as accurate as possible. \tabref{tab:shadow_ate_rmse_quads} provides a confusion matrix where rows represent the receiver's trajectory while columns represent the sender agent's trajectory. We evaluate only the shadow relocalizations that are not down-weighted during the \textit{joint alignment} stage. On average, the ATE across all evaluated shadow relocalizations is $7.32 \pm 3.05$\,cm. We observe that shadow frames originating from MH01 and MH02 and exchanged between each other achieve about 2.53 cm in error, reflecting the lower difficulty of MH01 and MH02 trajectories and their overlapping areas. Other trajectory pairs with lower error include MH03 $\rightarrow$ MH01 and MH03 $\rightarrow$ MH02 with 3~cm and 1.87~cm ATE, respectively. Outside of these shadow frames, the ATE RMSE is typically at least 6 cm in error. This is especially true for shadow frames exchanged between the following groups of trajectories, (MH01, MH02), (MH03,*), (MH04, MH05), which have little overlap between them other than the starting location. Additionally, the shadow relocalization ATEs also have very small standard deviations, signaling the consistency of relocalizations. 

\figref{fig:relocalization_eval} provides visualizations of the shadow relocalizations across the five trajectories, showing how the final shadow frames' poses closely match the ground-truth poses. By achieving high accuracy and wide spatial distribution across the trajectories, shadow relocalizations serve as reliable constraints for alignment.

\input{fig_latex/evaluations/inter_agent_constraints}

To motivate the usage of shadow relocalizations to create inter-agent constraints, we compare against the baselines' inter-agent constraint methodology on the MH12 and MH45 trajectories. Given a set of aligned MH12 and MH45 trajectories from \Sysname, we treat the successful shadow relocalizations as opportunities to test the baselines' inter-agent constraint methods. Not all relocalizations are used due to each method having different rejection policies, and for fairness, \Sysname uses the same inter-agent constraints that the baselines identify as valid. These methods also require frames from sender and receiver agent's maps, so we facilitate this by creating a constraint between the shadow frame and the best candidate frame retrieved during the shadow relocalization process. \tabref{tab:inter_agent_constraint_comparison} shows that \Sysname achieves a lower alignment error compared to most baselines. Only Swarm-SLAM beats \Sysname but not by a large margin and also requires stereo camera sensors. 

\parab{Codec.} \phantomsection\label{subsec:qual_eval_codec}
While shadow frames are integral in facilitating map alignment in \Sysname, they are costly to transmit, requiring 2.64 MB in 32-bit floating-point numbers (FP32) data. To address this issue and reduce the network bandwidth usage, we primarily use an FSQ autoencoder (\secref{sec:bandwidth}) to compress the MASt3R features. We benchmark our FSQ codec against alternative codec variants: quantization to floating-point precision 16 (FP16) and K-means vector-quantization (VQ)~\cite{video_google}. Quantizing from FP32 to FP16 halves the message size while K-means VQ is a lossy but training-free method to create codebooks for transmission.

\input{fig_latex/evaluations/bandwidth_tab}
\tabref{tab:codec_variant results} shows the ATE results of our different codec strategies. Each codec gradually reduces the original packet size from 2.64 MB (no compression) to 19.4 KB (FSQ). Despite the reduced packet size, the quad-runs remain stable at each compression level. In fact, the FSQ codec yields marginally better results on all quad configurations. We hypothesize that the additional loss terms used in training the FSQ codec improved the matching and retrieval performance in the shadow frame's decoded MASt3R features, leading to the small ATE improvement. Overall, we find that FSQ is strong at decreasing network overhead while preserving performance.

\input{fig_latex/evaluations/extended_window_tab}
\parab{Extended Window.} Identifying suitable candidate frames increases shadow relocalization success. Although expanding the candidate window improves accuracy, it incurs higher computational overhead. We evaluate window sizes $w \in \{0, 1, 3, 5\}$ to determine the optimal trade-off, as presented in \tabref{tab:window_size_ablation}. While $w=5$ yields the lowest error on three sequences (MH1235, MH1245, and MH2345) and $w=3$ on MH1345, $w=3$ achieves lower mean error than $w=0$ on all four combinations and than $w=1$ on all but MH1245. Concurrently, increasing the window size causes a gradual decline in throughput from 17.87 to 15.62 FPS\footnote{For this experiment, the four agents run across two desktops, hence the lower FPS compared to the desktop-reported two-agent FPS in \secref{sec:sys_pef}.}. Because $w=3$ balances accuracy gains with computational constraints, we adopt $w=3$ for our final implementation.

\subsection{System Performance}
\label{sec:sys_pef}
In this section, we evaluate \Sysname's system performance on our real-world prototype on our \textit{Office} benchmark.

\parab{System Overhead.}  \Sysname makes an effort to lower any additional overhead in GPU memory. For example, \Sysname periodically frees its CUDA memory cache to prevent out-of-memory errors. In the shadow cache, all received data, such as shadow frames and shadow map messages, live on the CPU for the majority of their lifetimes. Shadow frames only move once to the GPU at the time of relocalization, and shadow maps move to the GPU sparingly for map alignment before moving back to the CPU. To evaluate \Sysname's GPU memory overhead, we compare it with MASt3R-SLAM~\cite{murai2024_mast3rslam} on our custom data traces. For fairness, MASt3R-SLAM obtains the same periodic CUDA memory release optimization because its default PyTorch behavior reserves more than it allocates. \tabref{tab:laptop_gpu_memory} shows \Sysname's overhead compared to single-agent MASt3R-SLAM on the laptop deployment. In practice, \Sysname only reserves an average 2.63 GB of memory, only 13.9\% more than MASt3R-SLAM. Because PyTorch reserves more than it allocates, \Sysname peaks at 5.79 GB on average, still comfortably within the laptops' 8 GB limit and at 13.5\% overhead (+0.69 GB) over MASt3R-SLAM. Thus, \Sysname's GPU memory requirements keep deployment practical.

\input{fig_latex/evaluations/gpu_usage}

In terms of computational overhead, \Sysname only adds three new computations: the map-aware decision-making for selective sharing, shadow map alignment, and shadow relocalization. The first two computations are cheap and only require about 35-40~ms on average. Shadow frame relocalizations incur a higher cost of 0.3 seconds but run asynchronously, thus not impacting other modules such as the local mapping and PGO, and run intermittently. End-to-end, \Sysname achieves 9.18 FPS and 8.62 FPS on the real-world prototype's two-agent and four-agent runs. These FPS results amount to at most a 2 FPS decrease compared to a single-agent run. For reference, \Sysname runs at 38.93 FPS on average on desktop two-agent runs. With a FPS of 8.62, \Sysname runs in real-time.

\input{fig_latex/evaluations/latency}
\parab{Latency.}
Using our real-world prototype, we evaluate the latency incurred by each shadow-frame codec. \figref{fig:latency_cdf} shows the CDF of end-to-end shadow-frame latency, from the sender's timestamp to arrival at the receiver, for two to four agents over Wi-Fi Direct. We compare FSQ against three baselines: ``None'' sends uncompressed FP32 frames, FP16 halves their precision, and ``FP16 + Codebook'' combines quantization with K-means VQ (\secref{subsec:qual_eval_codec}). With two agents, FSQ shrinks each shadow frame to 19 KB and delivers it in 47 ms at the median, 85\% faster than None (2.6 MB, 318 ms) and 70\% faster than FP16 (1.3 MB, 159 ms); its 90th-percentile latency is 96 ms, against 347--416 ms for the baselines. FP16 + Codebook (494 KB) shortens transmission relative to FP16 but not end-to-end latency (181 ms), because the time spent before transmission, including encoding, offsets the saving. Thus, payload size alone does not determine latency, and FSQ is the only codec that is both compact and fast. The benefit grows with more agents. More shadow frames now share the channel, and traffic between two client agents is relayed through the group owner, so each frame crosses two radio hops. The baselines slow down accordingly, reaching median latencies of 295--596 ms with three agents and 276--585 ms with four, while FSQ's median barely moves (54 ms and 58 ms). Even FSQ's 90th-percentile latency (205 ms and 267 ms) stays below the median of every baseline. FSQ owes this to how briefly it occupies the channel: a frame spends a median of 10--14 ms on the wire, so only 26--43\% of FSQ transfers overlapped another, against 71--80\% for None, and relaying a frame through the group owner adds only 3--9 ms for FSQ but 234--290 ms for None and FP16. No shadow frame was lost with any codec: WebSockets runs over TCP, so all 993 frames arrived, and at the link layer at most 0.14\% of Wi-Fi transmissions were dropped and at most 1.6\% of TCP segments were retransmitted. FSQ also leaves the shared channel nearly idle: with four agents it needs at most 1.4 Mbps in the busiest second, whereas None peaks at 82 Mbps. FSQ therefore keeps shadow-frame latency low and nearly constant as the number of agents, and the contention on the shared Wi-Fi Direct channel, increases.

%% file: fig_latex/evaluations/arcore_data.tex
\begin{figure}[!bhpt]
    \centering

    \begin{minipage}[t]{0.31\linewidth}
        \centering
        \includegraphics[width=\linewidth]{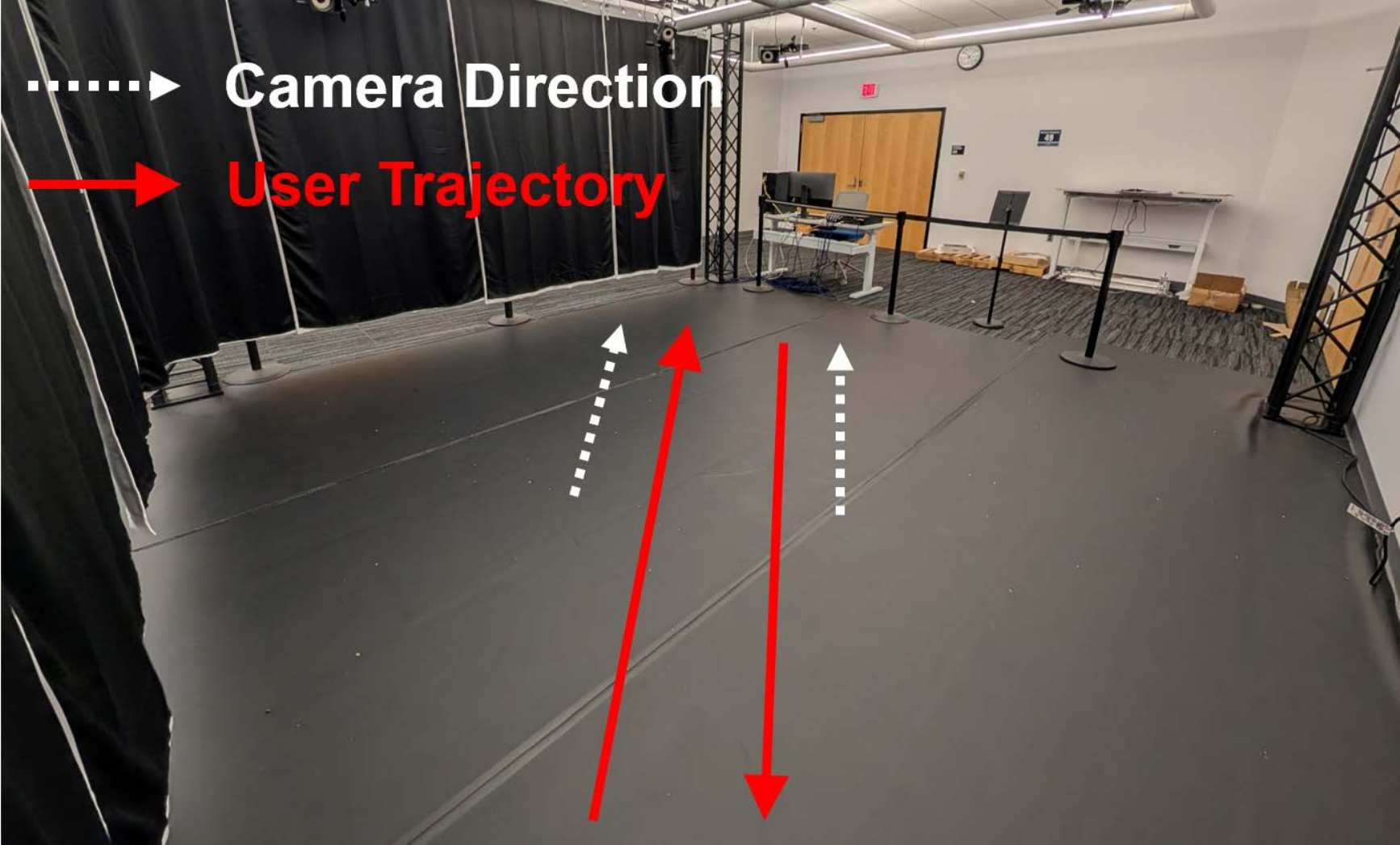}
        \centerline{\footnotesize (a) Forward-backward}
    \end{minipage}
    ~
    \begin{minipage}[t]{0.31\linewidth}
        \centering
        \includegraphics[width=\linewidth]{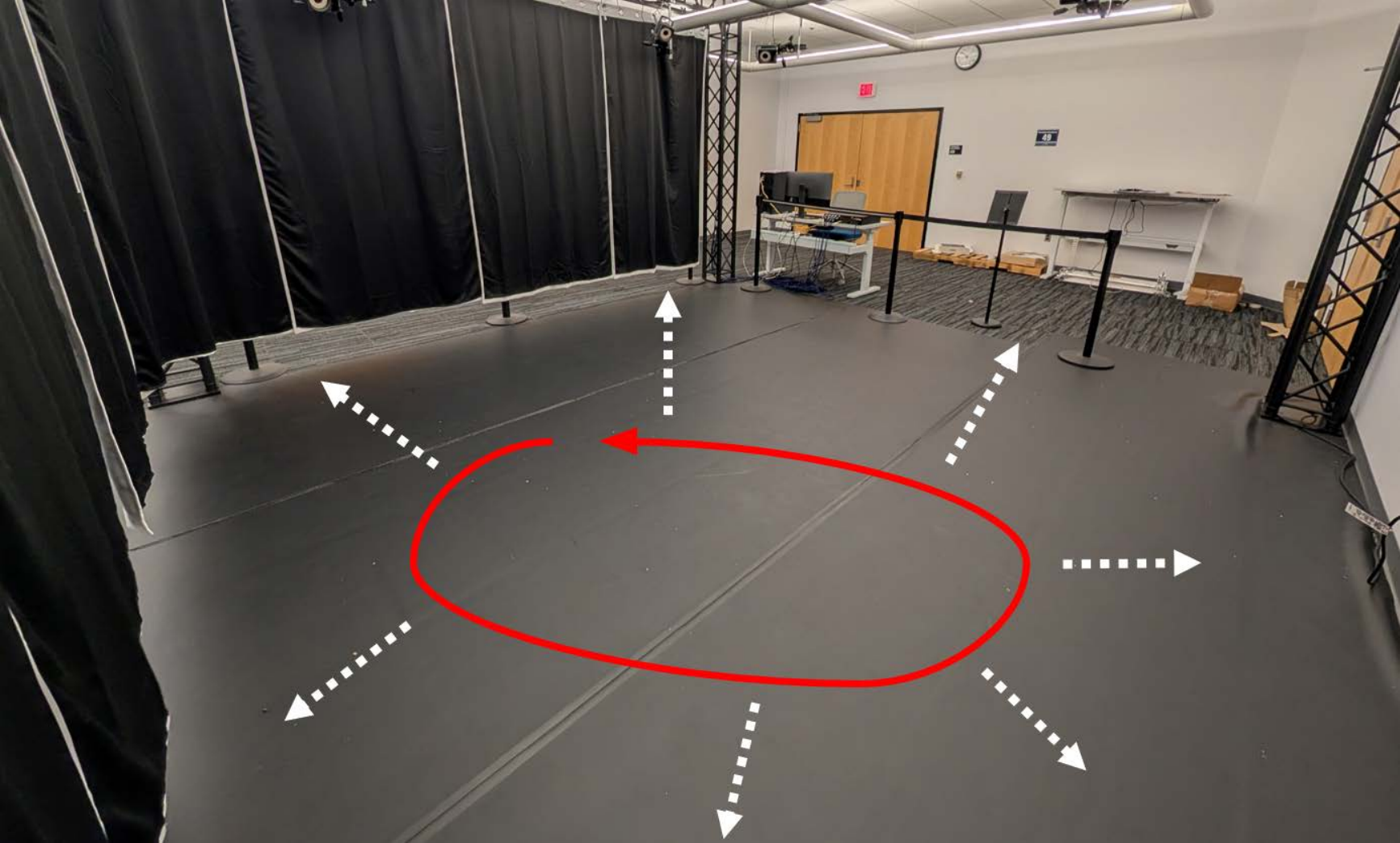}
        \centerline{\footnotesize (b) Circle}
    \end{minipage}
    ~
    \begin{minipage}[t]{0.31\linewidth}
        \centering
        \includegraphics[width=\linewidth]{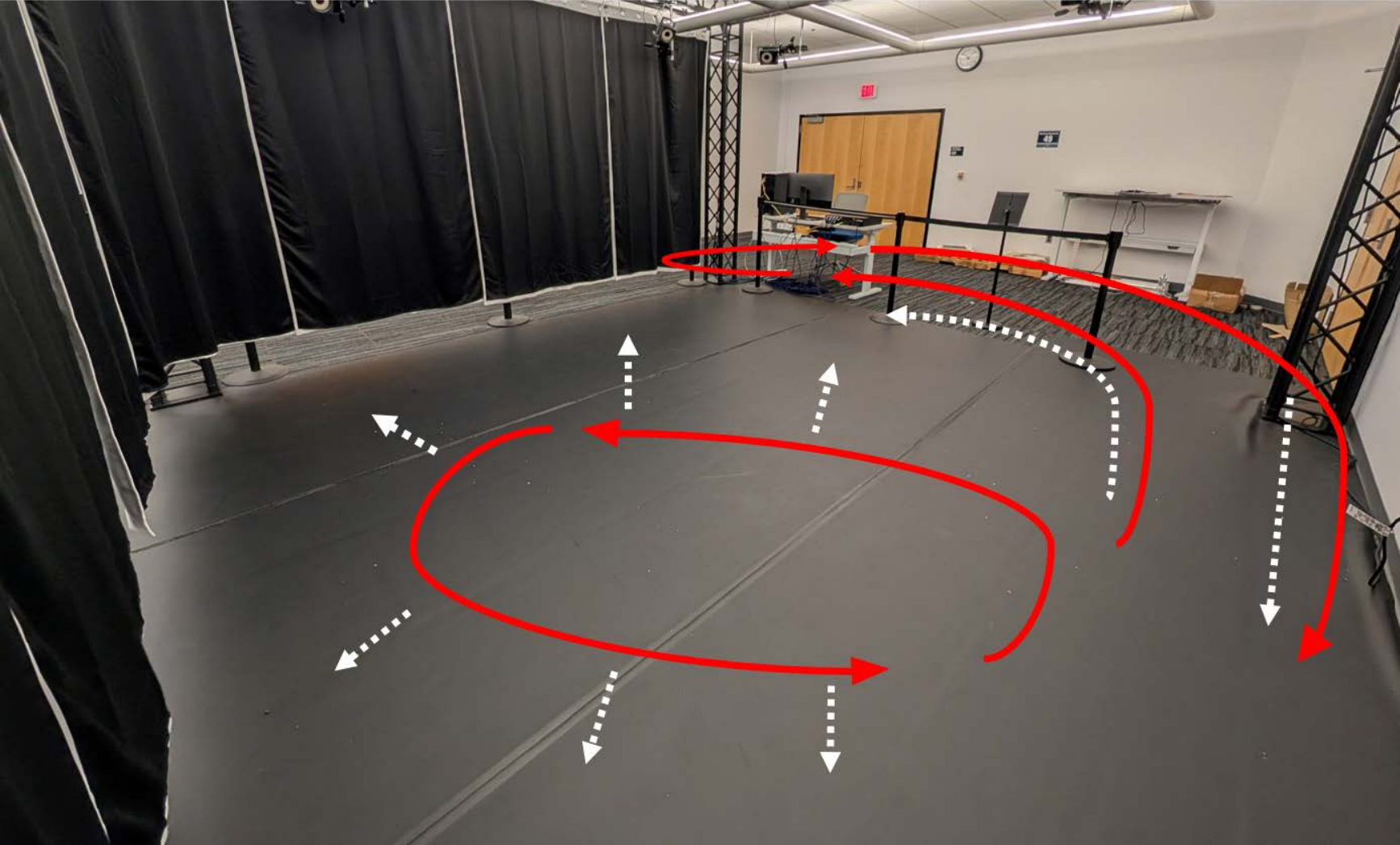}
        \centerline{\footnotesize (c) Long-horizon}
    \end{minipage}
    \vspace{-4mm}
    \caption{Illustration of user motion patterns in our custom dataset, for the ARCore benchmark.}
    \label{fig:case1}
    \vspace{-2mm}
\end{figure}

%% file: fig_latex/evaluations/real_world_prototype.tex
\begin{figure}[t]
    \centering
    \includegraphics[width=0.9\linewidth]{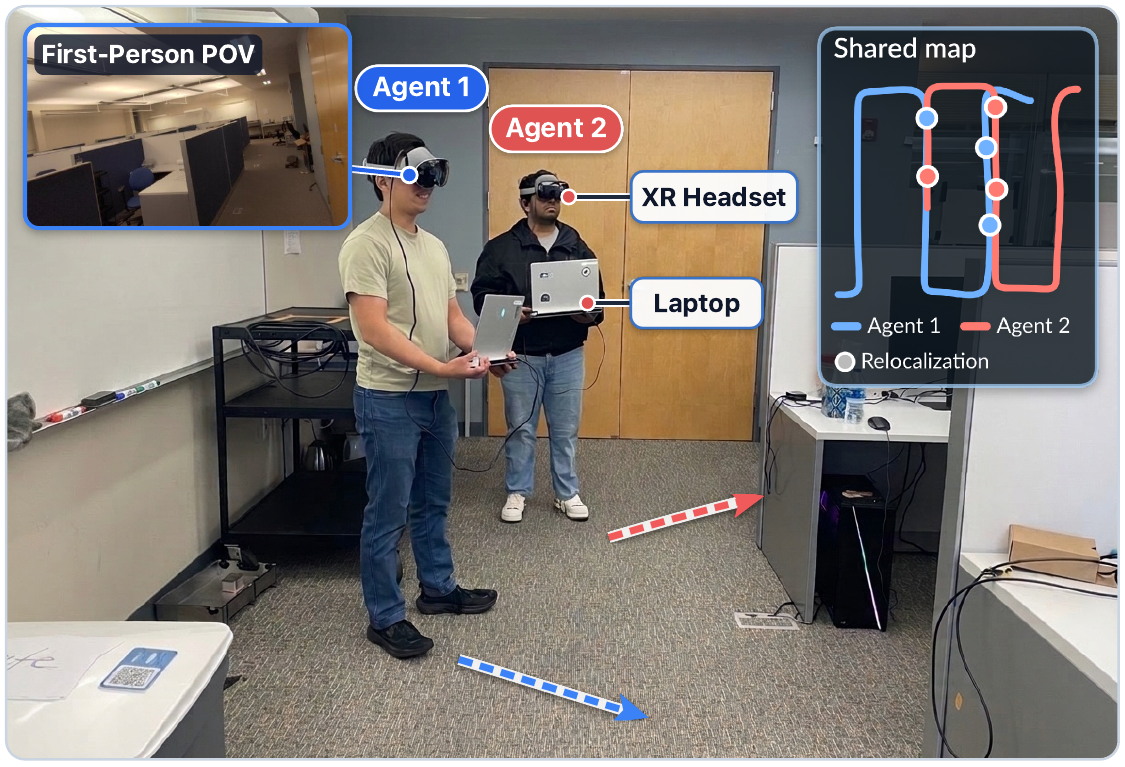}
    \vspace{-4mm}
    \caption{\textit{Office} Benchmark. \Sysname runs on laptops and receives first-person camera stream (top-left) from XR headsets over serial. The resulting map alignment (top-right) is made viewable to XR users.}
    \label{fig:real_world_prototype}
    \vspace{-2mm}
\end{figure}

%% file: fig_latex/evaluations/e2e_results_v2.tex
\begin{table*}[t]
\centering
\caption{End-to-end comparison on EuRoC Dataset. \Sysname achieves the lowest average ATE while transmitting 2.7--5$\times$ less data than the distributed baselines. TX is the total data sent per agent per run; Dist.\ marks distributed systems.}
\label{tab:euroc_multi_agent_results}
\label{tab:e2e_results_v2}
\setlength{\tabcolsep}{4pt}
\resizebox{\textwidth}{!}{%
\begin{tabular}{l|c|c|cc|cccccc}
\multirow{2}{*}{\textbf{System}} & \multirow{2}{*}{\textbf{Sensors}} & \multirow{2}{*}{\textbf{Dist.}}
  & \multicolumn{2}{c|}{\textbf{Total Average}}
  & \multicolumn{6}{c}{\textbf{ATE (cm) per Sequence Combination}} \\
\cmidrule(lr){4-5} \cmidrule(lr){6-11}
 & & & \textbf{ATE (cm)} & \textbf{TX (MB)}
  & \textbf{MH12} & \textbf{MH45} & \textbf{MH1235}
  & \textbf{MH1245} & \textbf{MH1345} & \textbf{MH2345} \\
\midrule
\midrule
COVINS-G~\cite{covins-g} & Stereo & X
  & $6.71 \pm 0.35$ & 74.78
  & $4.84 \pm 0.39$ & $8.59 \pm 0.32$ & $5.87 \pm \beststd{0.13}$
  & $8.04 \pm 0.69$ & $6.65 \pm 0.27$ & $\bestmean{6.28} \pm 0.29$ \\
COVINS-G~\cite{covins-g} & Mono + IMU & X
  & $7.91 \pm 5.63$ & 56.75
  & $3.10 \pm 0.27$ & $\bestmean{5.90} \pm 0.78$ & $\bestmean{5.30} \pm 0.71$
  & $14.61 \pm 16.98$ & $6.98 \pm 1.39$ & $11.58 \pm 13.66$ \\
CarMap~\cite{Fawad2020} & Stereo & X
  & $9.14 \pm 1.18$ & 30.25
  & $4.57 \pm 0.76$ & $12.55 \pm 1.43$ & $5.85 \pm 0.67$
  & $9.77 \pm 1.29$ & $10.61 \pm 0.81$ & $11.51 \pm 2.11$ \\
\midrule
Kimera-Multi~\cite{chang21icra_kimeramulti} & Stereo + IMU & \checkmark
  & $16.92 \pm 3.24$ & 4.59
  & $11.19 \pm 0.50$ & $9.92 \pm 0.25$ & $15.30 \pm 1.46$
  & $33.75 \pm 14.33$ & $16.07 \pm 1.21$ & $15.28 \pm 1.69$ \\
Swarm-SLAM~\cite{10321649} & Stereo & \checkmark
  & $8.57 \pm 1.66$ & 8.67
  & $4.91 \pm 1.73$ & $13.42 \pm 2.20$ & $6.51 \pm 1.52$
  & $10.28 \pm 2.52$ & $7.46 \pm 0.40$ & $8.84 \pm 1.59$ \\
\textbf{\Sysname (Ours)} & \textbf{Mono} & \checkmark
  & $\bestmean{5.80} \pm \beststd{0.11}$ & $\bestmean{1.73}$
  & $\bestmean{2.35} \pm \beststd{0.05}$ & $8.34 \pm \beststd{0.12}$ & $5.33 \pm 0.22$
  & $\bestmean{6.16} \pm \beststd{0.14}$ & $\bestmean{6.17} \pm \beststd{0.07}$ & $6.42 \pm \beststd{0.03}$ \\
\end{tabular}%
}
\end{table*}

%% file: fig_latex/evaluations/all_baselines_e2e_traj.tex

\begin{figure*}
    \centering
    \includegraphics[width=0.90\linewidth]{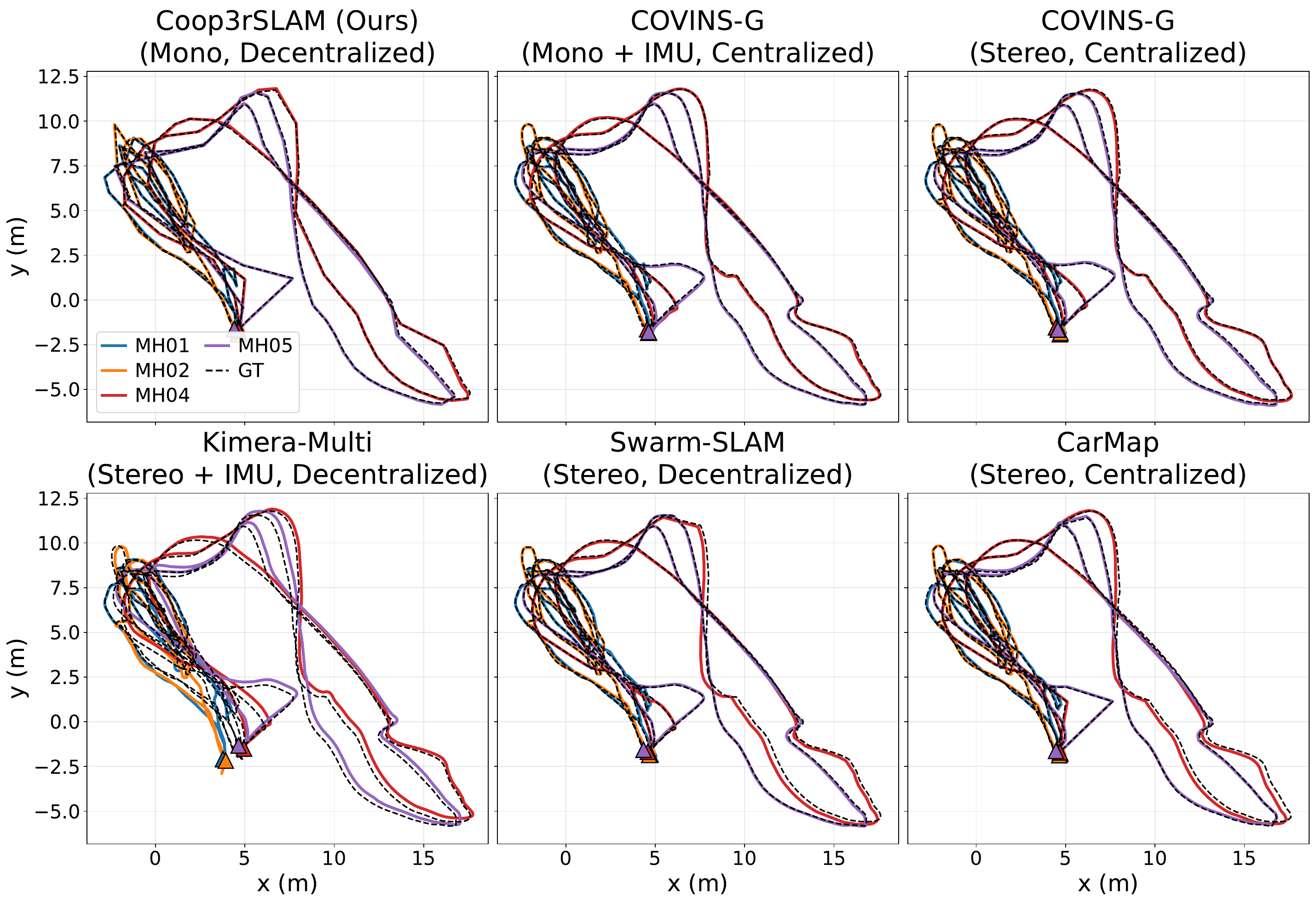}
    \vspace{-4mm}
    \caption{\Sysname Aligned Trajectories on the MH1245 Trajectory.}
    \label{fig:all_methods_traj_comparison}
    \vspace{-4mm}
\end{figure*}

%% file: fig_latex/evaluations/arcore_eval.tex
\begin{table}[t]
\centering
\caption{Comparison of Cloud Anchor and \Sysname on the ARCore benchmark across trajectory combinations (\emph{c}ircle, \emph{f}orward, and \emph{l}ong-horizon), reported as ATE (cm).}
\label{tab:arcore_results}
\resizebox{\columnwidth}{!}{%
\begin{tabular}{@{}lcccccccc@{}}
\toprule
\textbf{Method} & \emph{c}+\emph{c}+\emph{f} & \emph{c}+\emph{c}+\emph{l} & \emph{c}+\emph{f}+\emph{f} & \emph{c}+\emph{f}+\emph{l} & \emph{c}+\emph{l}+\emph{l} & \emph{f}+\emph{f}+\emph{l} & \emph{f}+\emph{l}+\emph{l} & \textbf{Avg.} \\
\midrule
Cloud Anchor~\cite{google_cloud_anchors} & 24.0 & 21.7 & 65.5 & 27.4 & 36.1 & 36.9 & 46.4 & 36.9 \\
\textbf{\Sysname (Ours)} & \textbf{2.7} & \textbf{5.6} & \textbf{4.4} & \textbf{5.7} & \textbf{5.9} & \textbf{6.5} & \textbf{5.7} & \textbf{5.2} \\
\bottomrule
\end{tabular}%
}
\end{table}

%% file: fig_latex/evaluations/ablation_table.tex
\begin{table*}[t]
\centering
\caption{Ablation study on four-agent sequence combinations.
$"-"$ indicates a component removed cumulatively from \Sysname.
We report combined-map ATE and the percentage of
runs successful in yielding a combined map of all agents. ATE is reported only from successful runs.
}
\vspace{-4mm}
\label{tab:ablation}
\setlength{\tabcolsep}{4pt}
\resizebox{\textwidth}{!}{%
\begin{tabular}{lcccccccc}
\toprule
& \multicolumn{2}{c}{\textbf{MH1235}}
& \multicolumn{2}{c}{\textbf{MH1245}}
& \multicolumn{2}{c}{\textbf{MH1345}}
& \multicolumn{2}{c}{\textbf{MH2345}} \\
\cmidrule(lr){2-3}
\cmidrule(lr){4-5}
\cmidrule(lr){6-7}
\cmidrule(lr){8-9}
\textbf{Configuration}
& \textbf{ATE (cm)} $\downarrow$ & \textbf{Success (\%)} $\uparrow$
& \textbf{ATE (cm)} $\downarrow$ & \textbf{Success (\%)} $\uparrow$
& \textbf{ATE (cm)} $\downarrow$ & \textbf{Success (\%)} $\uparrow$
& \textbf{ATE (cm)} $\downarrow$ & \textbf{Success (\%)} $\uparrow$ \\
\midrule
\Sysname
& \textbf{5.33} & 100
& \textbf{6.16} & 100
& \textbf{6.17} & 100
& \textbf{6.42} & 100 \\
$-$ Joint Alignment
& 8.88  & 100  & 9.15   & 100
& 8.75  & 100  & 8.31   & 100 \\
$-$ Deformable Alignment
& 8.26  & 100  & 10.62  & 100
& 9.50  & 100  & 10.76  & 100 \\
$-$ Pooling
& 10.79 & 100  & 47.49  & 100
& 14.79 & 100  & 16.49  & 100 \\
$-$ Selective Sharing
& 10.43 & 100  & 18.01  & 41.7
& 31.17 & 100  & 78.00  & 100 \\
$-$ Shadow Relocalization Reattempts
& 63.27 & 25.0 & 38.06  & 50.0
& 34.87 & 41.7 & 34.74  & 66.7 \\
$-$ Rejection Guards
& 55.82 & 25.0 & 77.32  & 41.7
& 32.19 & 83.3 & 100.76 & 66.7 \\
$-$ Damping
& 69.00 & 50.0 & 102.52 & 41.7
& 117.08 & 66.7 & 265.23 & 75.0 \\
$-$ Extended Window
& 53.09 & 25.0 & 119.55 & 16.7
& 26.36 & 25.0 & 95.32  & 25.0 \\
\bottomrule
\end{tabular}%
}
\vspace{-2mm}
\end{table*}

%% file: fig_latex/evaluations/shadow_relocalization_accuracy.tex
\begin{table}[t]
\centering
\caption{Trajectory pair-wise shadow relocalization ATE (cm). Each entry reports the
mean $\pm$ standard deviation over run pairs. Rows: receiver; Columns: sender.}
\vspace{-4mm}
\label{tab:shadow_ate_rmse_quads}
\resizebox{\linewidth}{!}{%
\begin{tabular}{@{}l|ccccc@{}}
 & MH01 & MH02
& MH03 & MH04 & MH05 \\
\midrule
MH01 & \textemdash    & $2.53 \pm 0.3$ & $3.00 \pm 1.7$ & $8.61 \pm 1.0$ & $9.05 \pm 1.3$ \\
MH02 & $2.61 \pm 1.1$ & \textemdash    & $1.87 \pm 0.7$ & $7.29 \pm 4.1$ & $7.94 \pm 1.8$ \\
MH03 & $7.41 \pm 2.2$ & $6.46 \pm 1.8$ & \textemdash    & $8.48 \pm 2.2$ & $9.72 \pm 0.7$ \\
MH04 & $8.91 \pm 1.4$ & $6.77 \pm 2.1$ & $7.53 \pm 1.2$ & \textemdash    & $6.60 \pm 0.9$ \\
MH05 & $10.68 \pm 3.1$ & $9.90 \pm 3.0$ & $9.14 \pm 2.4$ & $7.52 \pm 1.5$ & \textemdash \\
\end{tabular}
}
\vspace{-4mm}
\end{table}

%% file: fig_latex/evaluations/relocalizations_viz.tex
\begin{figure*}
    \centering
    \vspace{-4mm}
    \includegraphics[width=\linewidth]{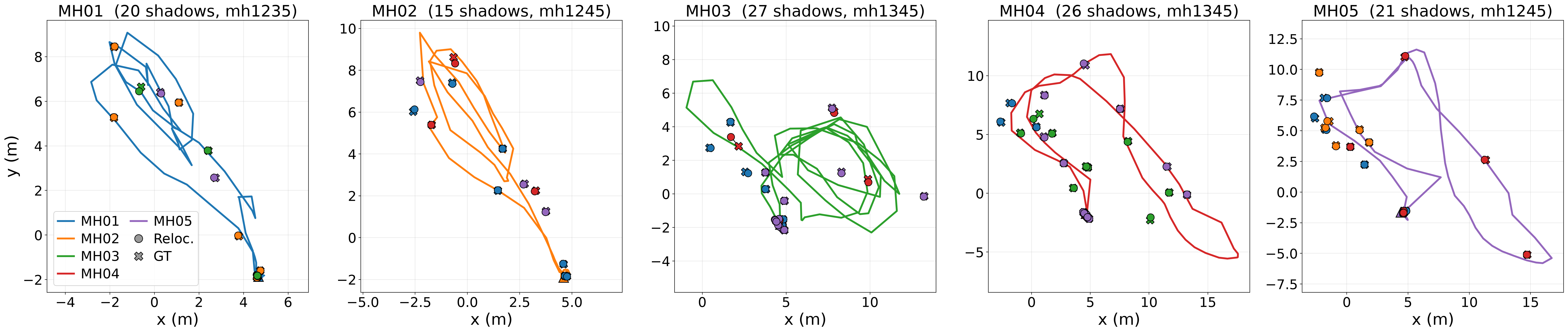}
    \vspace{-4mm}
    \caption{Relocalizations in the five EuRoC~\cite{Michael2016} MH trajectories. Circles denote the predicted pose of relocalized shadow frames while squares denote their ground-truth pose.  }
    \label{fig:relocalization_eval}
    \vspace{-4mm}
\end{figure*}


%% file: fig_latex/evaluations/inter_agent_constraints.tex
\begin{table}[t]
\centering
\caption{Comparison of inter-agent constraint estimation methods. Baseline column: replacing \sysname's estimator with the one from the corresponding baseline in each row. 
Both estimators use the same query and
candidate frames, taken from MH12 and MH45 runs.
}
\vspace{-4mm}
\label{tab:inter_agent_constraint_comparison}
\resizebox{\linewidth}{!}{%
\begin{tabular}{llcc}
\toprule
& & \multicolumn{2}{c}{\textbf{Combined-map ATE (cm)} $\downarrow$} \\
\cmidrule(lr){3-4}
\textbf{Baseline} & \textbf{Sensors}
  & \textbf{Baseline} & \textbf{\Sysname (Ours)} \\
\midrule
Kimera-Multi~\cite{chang21icra_kimeramulti} & Stereo + IMU     & 25.0         & \textbf{9.4} \\
COVINS-G~\cite{covins-g} & Stereo & 7.0          & \textbf{6.8} \\
Swarm-SLAM~\cite{10321649} & Stereo           & \textbf{7.5} & 7.8          \\
CarMap~\cite{Fawad2020} & Stereo           & 16.0         & \textbf{9.4} \\
\bottomrule
\end{tabular}
}
\end{table}


%% file: fig_latex/evaluations/bandwidth_tab.tex
\begin{table}[t]
  \centering
  \caption{Effect of the shadow-frame codec on combined-map ATE (cm) for the four-agent runs.}
  \vspace{-4mm}
  \label{tab:codec_variant results}
  \resizebox{\linewidth}{!}{%
  \begin{tabular}{l|c|ccccc}
    Codec & Packet Size & MH1235 & MH1245 & MH1345 & MH2345 \\
    \midrule
    None  & 2.64\,MB & 5.95 & 7.89 & 7.10 & 7.52 \\
    Quantization   & 1.32\,MB  & 5.96 & 8.08 & 8.06 & 7.44 \\
    K-means VQ  & 494\,KB    & 5.74 & 7.42 & 6.68 & 7.13 \\
    FSQ              & 19.4\,KB    & \textbf{5.33} & \textbf{6.16} & \textbf{6.17} & \textbf{6.42} \\
  \end{tabular}
  }
\end{table}

%% file: fig_latex/evaluations/extended_window_tab.tex
\begin{table}[t]
\centering
\caption{Effect of window size on combined-map ATE (cm) and final
tracking throughput (FPS) for four-agent EuRoC sequence combinations. Bold indicates
the lowest mean ATE or the highest mean FPS in each column.}
\vspace{-4mm}
\label{tab:window_size_ablation}
\setlength{\tabcolsep}{3pt}
\resizebox{\columnwidth}{!}{%
\begin{tabular}{@{}cccccc@{}}
\toprule
\textbf{Window} & \textbf{MH1235} & \textbf{MH1245}
& \textbf{MH1345} & \textbf{MH2345} & \textbf{FPS} \\
\midrule
0 & $6.96 \pm 0.57$ & $7.10 \pm 0.52$ & $7.32 \pm 0.35$
  & $7.85 \pm 0.25$ & $\mathbf{17.87 \pm 2.95}$ \\
1 & $7.81 \pm 5.36$ & $6.09 \pm 0.08$ & $6.38 \pm 0.14$
  & $6.83 \pm 0.39$ & $17.06 \pm 2.72$ \\
3 & $5.33 \pm 0.22$ & $6.16 \pm 0.14$ & $\mathbf{6.17 \pm 0.07}$
  & $6.42 \pm 0.03$ & $16.22 \pm 2.56$ \\
5 & $\mathbf{5.26 \pm 0.06}$ & $\mathbf{6.01 \pm 0.13}$ & $6.32 \pm 0.11$
  & $\mathbf{6.38 \pm 0.10}$ & $15.62 \pm 2.50$ \\
\bottomrule
\end{tabular}%
}
\end{table}

%% file: fig_latex/evaluations/gpu_usage.tex

\begin{table}[t]
\centering
\caption{Laptop GPU memory usage for \Sysname.
Overhead is measured relative to MASt3R-SLAM.}
\vspace{-4mm}
\label{tab:laptop_gpu_memory}
\resizebox{\columnwidth}{!}{%
\begin{tabular}{@{}lrrr@{}}
\toprule
\textbf{Metric} & \textbf{\Sysname}
& \textbf{MASt3R-SLAM} & \textbf{Overhead (GB)} \\
\midrule
Reserved                 & 2.63 & 2.31 & +0.32 (+13.9\%) \\
Peak & 5.79 & 5.10 & +0.69 (+13.5\%) \\
\bottomrule
\end{tabular}%
}
\vspace{-1mm}
\end{table}

%% file: fig_latex/evaluations/latency.tex
\begin{figure}
    \centering
    \includegraphics[width=\linewidth]{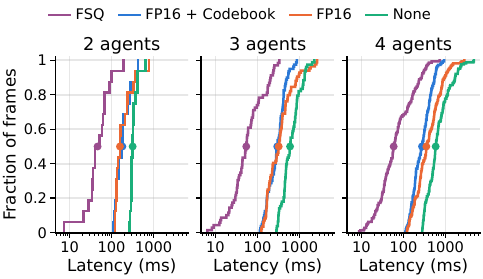}
    \vspace{-4mm}
    \caption{Latency CDF for 2 to 4 agent runs with different codecs (FSQ, FP16 + Codebook, FP16, and None).}
    \label{fig:latency_cdf}
\end{figure}


%% file: sections/5_discussion.tex
\section{Discussion} 
\parab{Relocalizations as Inter-Agent Constraints.} \Sysname exchanges shadow relocalization as a $\mathbf{Sim}(3)$ constraint formed on the receiver by its own 3D prior. The cost of cooperation shifts from the network to receiver-side inference, and where relocalizations land in a peer's map matters more than how many frames are sent. \Sysname transmits only 1.73\,MB per agent per run yet achieves the lowest average ATE (\tabref{tab:e2e_results_v2}), while removing selective sharing drops map completion on MH1245 to 41.7\% (\tabref{tab:ablation}).

For C-SLAM, run-to-run consistency matters as much as average accuracy: an occasional misaligned session is worse than slightly higher average error. Single back-end misplacements raise COVINS-G (Mono + IMU)'s standard deviation to 16.98\,cm on MH1245, whereas \Sysname stays at or below 0.22\,cm on every configuration. We therefore encourage C-SLAM evaluations to report mean and standard deviation over repeated live runs.

\parab{Limitations and Future Directions.} Shadow relocalization is most accurate when users' viewpoints overlap. Shadow frames exchanged between trajectories that poorly overlap carry 6 cm or more of error, against 1.9--3\,cm between well-overlapping ones (\tabref{tab:shadow_ate_rmse_quads}). Robust down-weighting limits their influence, but \Sysname cannot align regions that users never co-observe. Being monocular, each agent's map also has its own scale, and the relative scale between agents is estimated only from relocalizations, which is why the stereo-based Swarm-SLAM constraint is slightly more accurate in \tabref{tab:inter_agent_constraint_comparison}. Built-in stereo baselines or IMUs can supply the absolute scale needed to ground the maps.

On RTX 4060 laptops, \Sysname runs at 8.62\,FPS with four agents.
Cooperation costs at most 2\,FPS (\secref{sec:sys_pef}); the rest is foundation-model inference. On the same GPU class, MASt3R-SLAM runs at 2\,FPS~\cite{ec3rslam} or exhausts memory~\cite{hyvggtvo}, and VGGT-SLAM~2.0 reaches 3.3\,FPS~\cite{hyvggtvo}. Consequently, \Sysname is still competitive compared to even single-agent systems on our testbed.

Finally, we evaluate up to four agents in static scenes. Larger groups call for per-peer sharing budgets and relay-aware topologies, since client-to-client Wi-Fi Direct traffic already crosses the group owner. Because agents need only shadow frames rather than the session history, late joiners or agents that disconnect and rejoin are a natural extension. More agents moving through the scene motivate masking dynamic content before relocalization.

%% file: sections/6_related_works.tex
\section{Related Work} 

\parab{Centralized.} Centralized SLAM highly relies on a central server. CarMap~\cite{Fawad2020} builds on ORB-SLAM2~\cite{Mur2017} to track each vehicle
locally using ORB features~\cite{Rublee2011}. Each vehicle uploads
compact map segments or map updates to a cloud service, which
stitches new segments into the shared map or applies updates to
existing regions. COVINS \cite{Schmuck2021, covins-g} enhances ORB-based visual odometry by incorporating an inertial measurement unit (IMU). 


\parab{Distributed.} Fully-distributed SLAM requires agents to identify accurate inter-agent constraints amongst themselves. Kimera-Multi~\cite{chang21icra_kimeramulti} proposes using outlier-rejection techniques such as pairwise consistency maximization and graduated non-convexity. Recently, Swarm-SLAM~\cite{10321649} has proposed a sparse-budgeted loop closure detection algorithm based on connectivity maximization. 

\parab{Dense Feed-Forward Geometry Estimation.} Traditional simultaneous localization and mapping (SLAM) frameworks heavily rely on hand-crafted visual descriptors, such as ORB~\cite{Rublee2011} and SIFT~\cite{sift} to recover the 6 degree-of-freedom (6DoF) camera trajectory. While computationally lightweight, these methods do not capture dense geometry that can improve trajectory estimation. To overcome these limitations, a paradigm shift has emerged toward data-driven, feed-forward geometry estimation.

\parae{DUSt3R}. Instead of decoupling feature matching from geometric optimization, foundational 3D vision models predict dense structure and camera extrinsics directly from raw images in a single forward pass. DUSt3R~\cite{dust3r_cvpr24} pioneered this space by treating 3D reconstruction as a regression task over pixel-aligned dense pointmaps. By training end-to-end on image pairs, DUSt3R bypasses the need for explicit camera intrinsics or prior calibration. 


\parae{MASt3R}. MASt3R~\cite{mast3r_eccv24} builds directly on DUSt3R by introducing a fast local feature matching head, a common subproblem in the classical descriptor-based SLAM, into the transformer blocks. Consequently, MASt3R-SLAM~\cite{murai2024_mast3rslam} and MASt3R-SFM~\cite{duisterhof2025mastrsfm} both leverage MASt3R in solving the SLAM problem.

%% file: sections/7_conclusion.tex
\section{Conclusion}
\label{sec:conclusion}
We design and implement \sysname which introduces relocalizations as a method to identify direct correspondences between agents' trajectories. Relocalizations occur by exchanging MASt3R-encoded frames among agents over intermittent P2P connections and have high accuracy due to MASt3R's 3D geometric priors. Through these direct correspondences, our framework has strong inter-agent constraints for downstream map alignment. 
 Evaluations compared to state-of-the-art baselines demonstrate the effectiveness of our approach. \sysname achieves an exceptional global map error of 5.80 cm on average, outperforming decentralized baselines by 32.3\%--65.7\% and matching centralized baselines while transmitting $2.7\times$-$43.2\times$ less data. This accuracy is validated on our real-world comparison against industrial C-SLAM solutions. Furthermore, system evaluations confirm that \sysname is highly practical for decentralized deployment. On our real-world prototype, \sysname requires only 0.7 GB more in GPU memory compared to single-agent instances and runs at 8.6 FPS in four-agent groups. Overall, we believe that \sysname fills an important gap in enabling infrastructure-less cooperative SLAM. 


%% file: sections/z_appendix.tex
\section{Appendix} 
\subsection{Additional Details on Map Alignment}
\label{app:gpgo}
We implement both PGO stages of \S3.3 in GTSAM~\cite{Dellaert26zenodo_GTSAM_4_3} using Levenberg-Marquardt optimization (up to 100 iterations).

In \emph{joint alignment}, the ego agent holds its own coordinate frame fixed as the reference and solves simultaneously for the $\mathrm{Sim}(3)$ transforms $\{\mathbf{T}_a^b\}$ of all connected peers using relocalizations across \emph{all} agent pairs (including peer-to-peer relocalizations).
The solve is initialized by growing a spanning tree of pairwise Umeyama fits from the reference agent, admitting any peer with at least 3 relocalizations to already-placed agents.
Each relocalization residual $\mathbf{r} \in \mathbb{R}^7$ is evaluated in decoupled translation (normalized by the holder's median keyframe spacing), rotation, and log-scale blocks, scaled by the median absolute deviation (MAD) of the current residuals, and optimized via Levenberg-Marquardt under Cauchy iteratively reweighted least squares (IRLS, 6 iterations, weight $c = 2.3849$).
A per-agent acceptance gate verifies the final Cauchy weights of each peer's incident relocalizations, dropping any failing peer and re-solving.
(During live execution, online per-peer $\mathrm{Sim}(3)$ updates for selective sharing run a lightweight GTSAM~\cite{Dellaert26zenodo_GTSAM_4_3} Levenberg-Marquardt solve with a Huber kernel, $\delta = 1.345$, per peer.)

In \emph{deformable alignment}, all placed keyframes are first transformed into the ego frame using the refined $\{\mathbf{T}_a^b\}$, and every local keyframe pose becomes an optimization variable with the reference agent's first keyframe fixed to remove gauge freedom.
Intra-agent factors (Eqs.~4--5) preserve each trajectory's local geometry under a relative-error noise model ($\sigma_t = \max(\text{edge length}, \text{keyframe spacing})$), while inter-agent factors (Eq.~6, up to $k=3$ candidates per relocalization, normalized by $1/\sqrt{k}$ so each relocalization carries unit total weight) inherit the final Cauchy weights from joint alignment without an inter-agent scale term.
The sparse $\mathrm{Sim}(3)$ system is solved with damped Gauss-Newton/Levenberg-Marquardt; a deformation guard rejects the update and retains the rigid joint alignment if the solve fails to converge or deforms any agent's local map beyond a fixed bound.

\subsection{Alignment-Only Weak Relocalizations}
\label{app:weak_reloc}
Strict binary admission control (\S\ref{para:shadow_reloc}) is essential to prevent false-positive shadow frames from corrupting an agent's local map.
However, in challenging wide-baseline overlap regions (such as Euroc~\cite{Michael2016} traces), valid shadow frames frequently achieve partial geometric agreement that falls just short of the strict acceptance threshold.
Discarding these near-misses outright loses useful inter-agent constraints that can improve alignment.

To recover useful geometric signal from these near-misses without risking local map integrity, \Sysname retains shadow frames that fail strict acceptance yet clear a lower minimum-support floor on at least one candidate group.
We set this floor to a match fraction of $0.05$, against the strict acceptance threshold $\tau_{\mathrm{acc}}=0.3$ inherited from MASt3R-SLAM~\cite{murai2024_mast3rslam}.
For such a frame, the receiver solves for \emph{only} the shadow frame's $\mathrm{Sim}(3)$ pose against its matched candidate edges while holding all local keyframes completely fixed, and applies the same step and depth guards used in \textit{admission control}~(\secref{sec:reloc}).
If the pose passes both guards, it is stored solely as a relative transform anchored to its best-matched local keyframe.
This constraint is strictly isolated from local SLAM. Consequently, the sender continues to target that region as uncovered; if a later reattempt achieves stronger weak-band support it upgrades the stored constraint, and if a reattempt passes strict admission control, the resulting accepted shadow frame supersedes the weak constraint entirely.

During downstream two-stage map alignment (\secref{sec:align}), each alignment-only constraint is reconstructed in the receiver's current frame via its anchor keyframe and included in both the joint and deformable PGO stages.
Rather than assigning full weight, each weak constraint receives a prior weight equal to the fraction of acceptance evidence it attained across its candidate groups:
\begin{equation}
w = \frac{\sum_{g} \min\!\left(s_g,\, \tau_{\mathrm{acc}}\right)}{N_g \, \tau_{\mathrm{acc}}} \in (0, 1],
\label{eq:weak_weight}
\end{equation}
where $s_g$ is the match score of candidate group $g$, $N_g$ is the number of candidate groups, and $\tau_{match}$ is the match fraction score threshold (so fully accepted relocalizations carry $w=1$).
Combined with robust Cauchy reweighting inside the alignment optimizer, genuine near-miss anchors gently stabilize otherwise sparse overlap regions across runs, while any geometrically inconsistent weak matches are automatically down-weighted.

\input{fig_latex/appendix/weak_constraints}
\tabref{tab:weak_reloc} compares \Sysname keeping only strictly accepted shadow relocalizations against also keeping alignment-only weak constraints.
On all four four-agent combinations, weak constraints lower combined-map ATE by 0.9--2.1\,cm.
With strict admission alone, the near-miss relocalizations that anchor sparse overlap regions (e.g., the start area shared by MH01/MH02 and MH05) rarely clear the threshold, so these combinations consistently settle into a worse alignment; weak constraints retain those anchors in every run.
The two-agent pairs, which do not depend on such anchors, change by at most 0.14\,cm.
With weak constraints, \Sysname outperforms COVINS-G on five of the six combinations (all except MH2345), compared with two of six (MH12, MH45) with strict admission alone.

\subsection{Pose-Guided Loops} Herein, we detail an optimization that, while not necessary for multi-agent coordination, improves accuracy on loop-heavy trajectories, \ie trajectories that return to previously visited scenes. \textit{Pose-guided loops} target revisits that loop-closure candidate retrieval misses. \Sysname retrieves loop-closure candidates with the same candidate retrieval used for shadow relocalization (\secref{sec:reloc}). When an agent loops through the environment, however, the retrieved candidates are dominated by its most recent keyframes, which are already connected through tracking. We therefore modify retrieval to prioritize older keyframes over the most recent ones and, similar to the proximity loop closure of DPV-SLAM~\cite{dpvslam}, additionally propose an older keyframe that is estimated to be close to the new keyframe with a similar viewing direction. As with any candidate, an edge is added only if the pair passes the match-fraction threshold $\tau_{match}$. 
\textit{Pose-guided loops} had the most impact on EuRoC MH04, reducing its mean ATE from 13.1\,cm to 9.2\,cm, and thus improved combined-map RMSE on Euroc configurations containing MH04. The other MH trajectories did not change in accuracy.


%% file: fig_latex/appendix/weak_constraints.tex
\begin{table}[ht]
\centering
\caption{Combined-map ATE (cm, mean $\pm$ std over runs) when \Sysname keeps only strictly accepted shadow relocalizations, and when it also keeps alignment-only weak constraints, with COVINS-G (stereo) as reference. Best mean and best std per row in bold.}
\label{tab:weak_reloc}
\resizebox{\columnwidth}{!}{%
\begin{tabular}{lccc}
\toprule
Set & Strict only & Strict + Weak (Ours) & COVINS-G (stereo) \\
\midrule
MH12   & $\bestmean{2.31} \pm \beststd{0.00}$ & $2.35 \pm 0.05$ & $4.84 \pm 0.39$ \\
MH45   & $\bestmean{8.20} \pm \beststd{0.02}$ & $8.34 \pm 0.12$ & $8.59 \pm 0.32$ \\
MH1235 & $7.45 \pm \beststd{0.04}$ & $\bestmean{5.33} \pm 0.22$ & $5.87 \pm 0.13$ \\
MH1245 & $8.10 \pm 0.45$ & $\bestmean{6.16} \pm \beststd{0.14}$ & $8.04 \pm 0.69$ \\
MH1345 & $7.69 \pm 0.25$ & $\bestmean{6.17} \pm \beststd{0.07}$ & $6.65 \pm 0.27$ \\
MH2345 & $7.34 \pm 0.04$ & $6.42 \pm \beststd{0.03}$ & $\bestmean{6.28} \pm 0.29$ \\
\bottomrule
\end{tabular}%
}
\end{table}

%% file: references.bib
@inproceedings{hu2025xr,
  title={XR Reality Check: What Commercial Devices Deliver for Spatial Tracking},
  author={Hu, Tianyi and Du, Tianyuan and Qu, Zhehan and Gorlatova, Maria},
  booktitle={2025 IEEE International Symposium on Mixed and Augmented Reality (ISMAR)},
  pages={932--942},
  year={2025},
  organization={IEEE}
}

@inproceedings{huang2024replayar,
  title={ReplayAR: A tool for visual evaluation of mixed reality},
  author={Huang, Zijian and Shu, Cary and Qiu, Hang and Chen, Jiasi},
  booktitle={Proceedings of the 30th Annual International Conference on Mobile Computing and Networking},
  pages={2106--2112},
  year={2024}
}

@inproceedings{murai2024_mast3rslam,
  title={{MASt3R-SLAM}: Real-Time Dense {SLAM} with {3D} Reconstruction Priors},
  author={Murai, Riku and Dexheimer, Eric and Davison, Andrew J.},
  booktitle={Proceedings of the IEEE/CVF Conference on Computer Vision and Pattern Recognition},
  year={2025},
}

@misc{arkit,
Title = {Apple ARKit},
howpublished = {\url{https://developer.apple.com/augmented-reality/arkit/}
},
year=2023
}

@InProceedings{Mor1978,
author="Mor{\'e}, Jorge J.",
editor="Watson, G. A.",
title="The Levenberg-Marquardt algorithm: Implementation and theory",
booktitle="Numerical Analysis",
year="1978",
publisher="Springer Berlin Heidelberg",
address="Berlin, Heidelberg",
pages="105--116",
isbn="978-3-540-35972-2"
}

@INPROCEEDINGS{Rublee2011,
  author={Rublee, Ethan and Rabaud, Vincent and Konolige, Kurt and Bradski, Gary},
  booktitle={2011 International Conference on Computer Vision}, 
  title={ORB: An efficient alternative to SIFT or SURF}, 
  year={2011},
  volume={},
  number={},
  pages={2564-2571},
  doi={10.1109/ICCV.2011.6126544}
}

@article{Michael2016,
author = {Michael Burri and Janosch Nikolic and Pascal Gohl and Thomas Schneider and Joern Rehder and Sammy Omari and Markus W Achtelik and Roland Siegwart},
title ={The EuRoC micro aerial vehicle datasets},
journal = {The International Journal of Robotics Research},
volume = {35},
number = {10},
pages = {1157-1163},
year = {2016},
doi = {10.1177/0278364915620033}
}

@ARTICLE{Mur2017,
  author={Mur-Artal, Raúl and Tardós, Juan D.},
  journal={IEEE Transactions on Robotics}, 
  title={ORB-SLAM2: An Open-Source SLAM System for Monocular, Stereo, and RGB-D Cameras}, 
  year={2017},
  volume={33},
  number={5},
  pages={1255-1262},
  doi={10.1109/TRO.2017.2705103}
}

@article{Schmuck2019,
  author = {Schmuck, Patrik and Chli, Margarita},
  title = {CCM-SLAM: Robust and efficient centralized collaborative monocular simultaneous localization and mapping for robotic teams},
  journal = {Journal of Field Robotics},
  volume = {36},
  number = {4},
  pages = {763-781},
  doi = {https://doi.org/10.1002/rob.21854},
  year = {2019}
}

@inproceedings {Fawad2020,
author = {Fawad Ahmad and Hang Qiu and Ray Eells and Fan Bai and Ramesh Govindan},
title = {{CarMap}: Fast 3D Feature Map Updates for Automobiles },
booktitle = {17th USENIX Symposium on Networked Systems Design and Implementation (NSDI 20)},
year = {2020},
isbn = {978-1-939133-13-7},
address = {Santa Clara, CA},
pages = {1063--1081},
publisher = {USENIX Association},
month = feb
}

@INPROCEEDINGS{Geneva2020,
  author={Geneva, Patrick and Eckenhoff, Kevin and Lee, Woosik and Yang, Yulin and Huang, Guoquan},
  booktitle={2020 IEEE International Conference on Robotics and Automation (ICRA)}, 
  title={OpenVINS: A Research Platform for Visual-Inertial Estimation}, 
  year={2020},
  volume={},
  number={},
  pages={4666-4672},
  doi={10.1109/ICRA40945.2020.9196524}
}

@INPROCEEDINGS{Schmuck2021,
  author={Schmuck, Patrik and Ziegler, Thomas and Karrer, Marco and Perraudin, Jonathan and Chli, Margarita},
  booktitle={2021 IEEE International Symposium on Mixed and Augmented Reality Adjunct (ISMAR-Adjunct)}, 
  title={COVINS: Visual-Inertial SLAM for Centralized Collaboration}, 
  year={2021},
  volume={},
  number={},
  pages={171-176},
  doi={10.1109/ISMAR-Adjunct54149.2021.00043}
}

@inproceedings {Jingao2022,
  author = {Jingao Xu and Hao Cao and Zheng Yang and Longfei Shangguan and Jialin Zhang and Xiaowu He and Yunhao Liu},
  title = {{SwarmMap}: Scaling Up Real-time Collaborative Visual {SLAM} at the Edge},
  booktitle = {19th USENIX Symposium on Networked Systems Design and Implementation (NSDI 22)},
  year = {2022},
  isbn = {978-1-939133-27-4},
  pages = {977--993},
  publisher = {USENIX Association},
}

@article{Ben2022,
author = {Ben Ali, Ali J. and Kouroshli, Marziye and Semenova, Sofiya and Hashemifar, Zakieh Sadat and Ko, Steven Y. and Dantu, Karthik},
title = {Edge-SLAM: Edge-Assisted Visual Simultaneous Localization and Mapping},
year = {2022},
issue_date = {January 2023},
volume = {22},
number = {1},
issn = {1539-9087},
doi = {10.1145/3561972},
journal = {ACM Trans. Embed. Comput. Syst.},
month = {oct}
}

@inproceedings{freear,
author = {Apicharttrisorn, Kittipat and Chen, Jiasi and Sekar, Vyas and Rowe, Anthony and Krishnamurthy, Srikanth V.},
title = {Breaking Edge Shackles: Infrastructure-Free Collaborative Mobile Augmented Reality},
year = {2023},
isbn = {9781450398862},
publisher = {Association for Computing Machinery},
address = {New York, NY, USA},
url = {https://doi.org/10.1145/3560905.3568546},
booktitle = {Proceedings of the 20th ACM Conference on Embedded Networked Sensor Systems},
pages = {1–15},
numpages = {15},
location = {Boston, Massachusetts},
series = {SenSys '22}
}

@inproceedings{dhakal2022slam,
  title={SLAM-share: visual simultaneous localization and mapping for real-time multi-user augmented reality},
  author={Dhakal, Aditya and Ran, Xukan and Wang, Yunshu and Chen, Jiasi and Ramakrishnan, KK},
  booktitle={Proceedings of the 18th International Conference on emerging Networking EXperiments and Technologies},
  pages={293--306},
  year={2022}
}

@inproceedings{dust3r_cvpr24,
      title={DUSt3R: Geometric 3D Vision Made Easy}, 
      author={Shuzhe Wang and Vincent Leroy and Yohann Cabon and Boris Chidlovskii and Jerome Revaud},
      booktitle = {CVPR},
      year = {2024}
}

@inproceedings{mast3r_eccv24,
      title={Grounding Image Matching in 3D with MASt3R}, 
      author={Vincent Leroy and Yohann Cabon and Jerome Revaud},
      booktitle = {ECCV},
      year = {2024}
}

@ARTICLE{10321649,
  author={Lajoie, Pierre-Yves and Beltrame, Giovanni},
  journal={IEEE Robotics and Automation Letters}, 
  title={Swarm-SLAM: Sparse Decentralized Collaborative Simultaneous Localization and Mapping Framework for Multi-Robot Systems}, 
  year={2024},
  volume={9},
  number={1},
  pages={475-482},
  doi={10.1109/LRA.2023.3333742}}

@misc{google_cloud_anchors,
  author       = {{Google}},
  title        = {{ARCore Cloud Anchors}},
  year         = {2025},
  howpublished = {\url{https://developers.google.com/ar/develop/cloud-anchors}},
  note         = {Accessed: 2026-05-31}
}

@inproceedings{
    duisterhof2025mastrsfm,
    title={{MAS}t3R-SfM: a Fully-Integrated Solution for Unconstrained Structure-from-Motion},
    author={Bardienus Pieter Duisterhof and Lojze Zust and Philippe Weinzaepfel and Vincent Leroy and Yohann Cabon and Jerome Revaud},
    booktitle={International Conference on 3D Vision 2025},
    year={2025},
    url={https://openreview.net/forum?id=5uw1GRBFoT}
}

@article{sift,
  author  = {Lowe, David G.},
  title   = {Distinctive Image Features from Scale-Invariant Keypoints},
  journal = {International Journal of Computer Vision},
  volume  = {60},
  number  = {2},
  pages   = {91--110},
  year    = {2004},
  doi     = {10.1023/B:VISI.0000029664.99615.94}}

@article{maggio2025vggt-slam,
  title={{VGGT-SLAM}: Dense RGB SLAM Optimized on the SL (4) Manifold},
  author={Maggio, Dominic and Lim, Hyungtae and Carlone, Luca},
  journal={Advances in Neural Information Processing Systems},
  volume={39},
  year={2025}
}

@INPROCEEDINGS{pcm,
  author={Mangelson, Joshua G. and Dominic, Derrick and Eustice, Ryan M. and Vasudevan, Ram},
  booktitle={2018 IEEE International Conference on Robotics and Automation (ICRA)}, 
  title={Pairwise Consistent Measurement Set Maximization for Robust Multi-Robot Map Merging}, 
  year={2018},
  volume={},
  number={},
  pages={2916-2923},
  doi={10.1109/ICRA.2018.8460217}}

@INPROCEEDINGS{chang21icra_kimeramulti,
  author={Chang, Yun and Tian, Yulun and How, Jonathan P. and Carlone, Luca},
  booktitle={2021 IEEE International Conference on Robotics and Automation (ICRA)}, 
  title={Kimera-Multi: a System for Distributed Multi-Robot Metric-Semantic Simultaneous Localization and Mapping}, 
  year={2021},
  volume={},
  number={},
  pages={11210-11218},
  doi={10.1109/ICRA48506.2021.9561090}
}

@article{Yang20ral-GNC,
  author = {Yang, H. and Antonante, P. and Tzoumas, V. and Carlone, L.},
  fullauthor = {Heng Yang, Pasquale Antonante, Vasileios Tzoumas, Luca Carlone},
  title = {Graduated Non-Convexity for Robust Spatial Perception: From Non-Minimal Solvers to Global Outlier Rejection},
  volume = {5},
  number = {2},
  pages = {1127--1134},
  journal = {{IEEE} Robotics and Automation Letters ({RA-L})},
  year = {2020}
}

@ARTICLE{heidenreich_umeyama,
  author={Umeyama, S.},
  journal={IEEE Transactions on Pattern Analysis and Machine Intelligence}, 
  title={Least-squares estimation of transformation parameters between two point patterns}, 
  year={1991},
  volume={13},
  number={4},
  pages={376-380},
  doi={10.1109/34.88573}}

@INPROCEEDINGS{ddfsam,
  author={Cunningham, Alexander and Paluri, Manohar and Dellaert, Frank},
  booktitle={2010 IEEE/RSJ International Conference on Intelligent Robots and Systems}, 
  title={DDF-SAM: Fully distributed SLAM using Constrained Factor Graphs}, 
  year={2010},
  volume={},
  number={},
  pages={3025-3030},
  doi={10.1109/IROS.2010.5652875}}

@article{surf,
  author  = {Bay, Herbert and Ess, Andreas and Tuytelaars, Tinne and Van Gool, Luc},
  title   = {Speeded-Up Robust Features ({SURF})},
  journal = {Computer Vision and Image Understanding},
  volume  = {110},
  number  = {3},
  pages   = {346--359},
  year    = {2008},
  doi     = {10.1016/j.cviu.2007.09.014}}

@article{younes2017keyframe,
  title     = {Keyframe-based monocular SLAM: Design, survey, and future directions},
  author    = {Younes, Georges and Asmar, Daniel and Shammas, Elie and Zelek, John},
  journal   = {Robotics and Autonomous Systems},
  volume    = {98},
  pages     = {67--88},
  year      = {2017},
  publisher = {Elsevier},
  doi       = {10.1016/j.robot.2017.09.010}
}

@article{taketomi2017visual,
  title   = {Visual SLAM algorithms: a survey from 2010 to 2016},
  author  = {Taketomi, Takafumi and Uchiyama, Hideaki and Ikeda, Sei},
  journal = {IPSJ Transactions on Computer Vision and Applications},
  volume  = {9},
  number  = {1},
  pages   = {16},
  year    = {2017},
  doi     = {10.1186/s41074-017-0027-2}
}

@article{tian2021distributed,
  author={Tian, Yulun and Khosoussi, Kasra and Rosen, David M. and How, Jonathan P.},
  journal={IEEE Transactions on Robotics},
  title={Distributed Certifiably Correct Pose-Graph Optimization},
  year={2021},
  volume={37},
  number={6},
  pages={2137--2156},
  doi={10.1109/TRO.2021.3072346}
}

@INPROCEEDINGS{covins-g,
  author={Patel, Manthan and Karrer, Marco and Bänninger, Philipp and Chli, Margarita},
  booktitle={2023 IEEE International Conference on Robotics and Automation (ICRA)}, 
  title={COVINS-G: A Generic Back-end for Collaborative Visual-Inertial SLAM}, 
  year={2023},
  volume={},
  number={},
  pages={2076-2082},
  doi={10.1109/ICRA48891.2023.10160938}}

@inproceedings{CooperScene,
  title={CooperScene: Multi-Modal Cooperative Autonomy Benchmark with C-V2X Communication Characterization},
  author={Bo Wu* and Ruoshen Mo* and Justin Yue and Yanyu Zhang and Janice Nguyen and Guoyuan Wu and Amit Roy-Chowdhury and Matthew J. Barth and Hang Qiu},
  booktitle={European Conference on Computer Vision},
  year={2026},
}

@INPROCEEDINGS{kitti,
  author={Geiger, Andreas and Lenz, Philip and Urtasun, Raquel},
  booktitle={2012 IEEE Conference on Computer Vision and Pattern Recognition}, 
  title={Are we ready for autonomous driving? The KITTI vision benchmark suite}, 
  year={2012},
  volume={},
  number={},
  pages={3354-3361},
  doi={10.1109/CVPR.2012.6248074}}

@INPROCEEDINGS{nuscene,
  author={Caesar, Holger and Bankiti, Varun and Lang, Alex H. and Vora, Sourabh and Liong, Venice Erin and Xu, Qiang and Krishnan, Anush and Pan, Yu and Baldan, Giancarlo and Beijbom, Oscar},
  booktitle={2020 IEEE/CVF Conference on Computer Vision and Pattern Recognition (CVPR)}, 
  title={nuScenes: A Multimodal Dataset for Autonomous Driving}, 
  year={2020},
  volume={},
  number={},
  pages={11618-11628},
  doi={10.1109/CVPR42600.2020.01164}}

@inproceedings{dai2017scannet,
    title={ScanNet: Richly-annotated 3D Reconstructions of Indoor Scenes},
    author={Dai, Angela and Chang, Angel X. and Savva, Manolis and Halber, Maciej and Funkhouser, Thomas and Nie{\ss}ner, Matthias},
    booktitle = {Proc. Computer Vision and Pattern Recognition (CVPR), IEEE},
    year = {2017}
}

@inproceedings{yeshwanth2023scannet++,
  title={Scannet++: A high-fidelity dataset of 3d indoor scenes},
  author={Yeshwanth, Chandan and Liu, Yueh-Cheng and Nie{\ss}ner, Matthias and Dai, Angela},
  booktitle={Proceedings of the IEEE/CVF International Conference on Computer Vision},
  pages={12--22},
  year={2023}
}

@InProceedings{Sun_2020_CVPR,
author = {Sun, Pei and Kretzschmar, Henrik and Dotiwalla, Xerxes and Chouard, Aurelien and Patnaik, Vijaysai and Tsui, Paul and Guo, James and Zhou, Yin and Chai, Yuning and Caine, Benjamin and Vasudevan, Vijay and Han, Wei and Ngiam, Jiquan and Zhao, Hang and Timofeev, Aleksei and Ettinger, Scott and Krivokon, Maxim and Gao, Amy and Joshi, Aditya and Zhang, Yu and Shlens, Jonathon and Chen, Zhifeng and Anguelov, Dragomir},
title = {Scalability in Perception for Autonomous Driving: Waymo Open Dataset},
booktitle = {Proceedings of the IEEE/CVF Conference on Computer Vision and Pattern Recognition (CVPR)},
month = {June},
year = {2020}
}

@ARTICLE{d2slam,
  author={Xu, Hao and Liu, Peize and Chen, Xinyi and Shen, Shaojie},
  journal={IEEE Transactions on Robotics}, 
  title={$D^{2}$SLAM: Decentralized and Distributed Collaborative Visual-Inertial SLAM System for Aerial Swarm}, 
  year={2024},
  volume={40},
  number={},
  pages={3445-3464},
  doi={10.1109/TRO.2024.3422003}}

@ARTICLE{doorslam,
  author={Lajoie, Pierre-Yves and Ramtoula, Benjamin and Chang, Yun and Carlone, Luca and Beltrame, Giovanni},
  journal={IEEE Robotics and Automation Letters}, 
  title={DOOR-SLAM: Distributed, Online, and Outlier Resilient SLAM for Robotic Teams}, 
  year={2020},
  volume={5},
  number={2},
  pages={1656-1663},
  doi={10.1109/LRA.2020.2967681}}

@INPROCEEDINGS{superglue,
  author={Sarlin, Paul-Edouard and DeTone, Daniel and Malisiewicz, Tomasz and Rabinovich, Andrew},
  booktitle={2020 IEEE/CVF Conference on Computer Vision and Pattern Recognition (CVPR)}, 
  title={SuperGlue: Learning Feature Matching With Graph Neural Networks}, 
  year={2020},
  volume={},
  number={},
  pages={4937-4946},
  doi={10.1109/CVPR42600.2020.00499}}

@ARTICLE{c_slam_survey,
  author={Lajoie, Pierre-Yves and Ramtoula, Benjamin and Wu, Fang and Beltrame, Giovanni},
  journal={Field Robotics}, 
  title={Towards Collaborative Simultaneous Localization and Mapping: A Survey of the Current Research Landscape}, 
  year={2022},
  volume={2},
  number={},
  pages={971-1000},
  doi={10.55417/fr.2022032}}

@INPROCEEDINGS{netvlad,
  author={Arandjelovic, Relja and Gronat, Petr and Torii, Akihiko and Pajdla, Tomas and Sivic, Josef},
  booktitle={2016 IEEE Conference on Computer Vision and Pattern Recognition (CVPR)}, 
  title={NetVLAD: CNN Architecture for Weakly Supervised Place Recognition}, 
  year={2016},
  volume={},
  number={},
  pages={5297-5307},
  doi={10.1109/CVPR.2016.572}}

@software{Dellaert26zenodo_GTSAM_4_3,
  author       = {Dellaert, Frank and GTSAM Contributors},
  title        = {GTSAM 4.3.0},
  month        = sep,
  year         = 2026,
  publisher    = {Zenodo},
  version      = {4.3.0},
  doi          = {10.5281/zenodo.22866773},
  url          = {https://doi.org/10.5281/zenodo.22866773},
}

@inproceedings{proxlink,
author = {Guan, Yongjie and Hou, Xueyu and Han, Bo and Deng, Yang and Yin, Mingrui and Han, Tao},
title = {ProxLink: A Lightweight Decentralized Synchronization Framework for Multi-User XR},
year = {2026},
isbn = {9798400725050},
publisher = {Association for Computing Machinery},
address = {New York, NY, USA},
url = {https://doi.org/10.1145/3795866.3844481},
doi = {10.1145/3795866.3844481},
booktitle = {Proceedings of the 32nd Annual International Conference on Mobile Computing and Networking},
pages = {1222–1239},
numpages = {18},
location = {Austin, TX, USA},
series = {MobiCom '26}
}

@INPROCEEDINGS{capella,
  author={Miller, John and Soltanaghai, Elahe and Duvall, Raewyn and Chen, Jeff and Bhat, Vikram and Pereira, Nuno and Rowe, Anthony},
  booktitle={2022 21st ACM/IEEE International Conference on Information Processing in Sensor Networks (IPSN)}, 
  title={Cappella: Establishing Multi-User Augmented Reality Sessions Using Inertial Estimates and Peer-to-Peer Ranging}, 
  year={2022},
  volume={},
  number={},
  pages={428-440},
  doi={10.1109/IPSN54338.2022.00041}}

@INPROCEEDINGS{video_google,
  author={Sivic and Zisserman},
  booktitle={Proceedings Ninth IEEE International Conference on Computer Vision}, 
  title={Video Google: a text retrieval approach to object matching in videos}, 
  year={2003},
  volume={},
  number={},
  pages={1470-1477 vol.2},
  doi={10.1109/ICCV.2003.1238663}}

@ARTICLE{graph_slam_tutorial,
  author={Grisetti, Giorgio and Kümmerle, Rainer and Stachniss, Cyrill and Burgard, Wolfram},
  journal={IEEE Intelligent Transportation Systems Magazine}, 
  title={A Tutorial on Graph-Based SLAM}, 
  year={2010},
  volume={2},
  number={4},
  pages={31-43},
  doi={10.1109/MITS.2010.939925}}

@INPROCEEDINGS{ec3rslam,
  author={Hu, Lingxiang and Oufroukh, Naima Ait and Bonardi, Fabien and Ghandour, Raymond},
  booktitle={2026 IEEE International Conference on Robotics and Automation (ICRA)}, 
  title={EC3R-SLAM: Efficient and Consistent Monocular Dense SLAM with Feed-Forward 3D Reconstruction}, 
  year={2026},
  volume={},
  number={},
  pages={5006-5013},
  doi={10.1109/ICRA57385.2026.11695732}}

@ARTICLE{hyvggtvo,
  author={Pang, Junxiang and Zhou, Lipu and Chen, Baojie and Wei, Zhenzhong},
  journal={IEEE Robotics and Automation Letters}, 
  title={HyVGGT-VO: Hybrid Dense Visual Odometry With Classical VO and Feed-Forward Model}, 
  year={2026},
  volume={11},
  number={10},
  pages={11633-11640},
  doi={10.1109/LRA.2026.3728304}}

@INPROCEEDINGS{dpvslam,
  author={Zhang, Wenzheng and Adachi, Kazuki and Hara, Yoshitaka and Nakamura, Sousuke},
  booktitle={2026 IEEE/SICE International Symposium on System Integration (SII)}, 
  title={Loop Closure using AnyLoc Visual Place Recognition in DPV-SLAM}, 
  year={2026},
  volume={},
  number={},
  pages={1216-1221},
  doi={10.1109/SII64115.2026.11404452}}

@ARTICLE{barfoot2014associating,
  author={Barfoot, Timothy D. and Furgale, Paul T.},
  journal={IEEE Transactions on Robotics}, 
  title={Associating Uncertainty With Three-Dimensional Poses for Use in Estimation Problems}, 
  year={2014},
  volume={30},
  number={3},
  pages={679-693},
  doi={10.1109/TRO.2014.2298059}}

@INPROCEEDINGS{smith1987estimating,
  author={Smith, R. and Self, M. and Cheeseman, P.},
  booktitle={Proceedings. 1987 IEEE International Conference on Robotics and Automation}, 
  title={Estimating uncertain spatial relationships in robotics}, 
  year={1987},
  volume={4},
  number={},
  pages={850-850},
  doi={10.1109/ROBOT.1987.1087846}}
